\documentclass[11pt]{article}

\usepackage[margin=1in]{geometry}
\usepackage[T1]{fontenc}
\usepackage{times}
\usepackage{microtype}
\usepackage{amsmath,amssymb,amsthm}
\usepackage[round]{natbib}
\usepackage{graphicx}
\usepackage{url}
\usepackage[table]{xcolor}
\usepackage{booktabs}
\usepackage{makecell}
\usepackage{adjustbox}
\usepackage[colorlinks=true,linkcolor=blue!60!black,citecolor=blue!60!black,urlcolor=blue!60!black]{hyperref}

\definecolor{oursbg}{RGB}{232,240,250}
\definecolor{worst}{RGB}{192,0,0}

\title{Speckle, Looks, and Coherent Nuisance:\\ The Sample Complexity of Learning from Coherent Wireless Measurements}

\theoremstyle{plain}
\newtheorem{theorem}{Theorem}
\newtheorem{lemma}[theorem]{Lemma}
\newtheorem{proposition}[theorem]{Proposition}
\newtheorem{corollary}[theorem]{Corollary}
\newtheorem{conjecture}[theorem]{Conjecture}
\theoremstyle{definition}

\newtheorem{remark}[theorem]{Remark}
\newtheorem{assumption}{Assumption}

\newenvironment{keywords}{\par\medskip\noindent\textbf{Keywords:}\ }{\par}

\newcommand{\CC}{\mathbb{C}}
\newcommand{\RR}{\mathbb{R}}
\newcommand{\EE}{\mathbb{E}}
\newcommand{\CN}{\mathcal{CN}}
\newcommand{\Herm}{\mathrm{Herm}}
\newcommand{\trace}{\operatorname{tr}}
\newcommand{\Var}{\operatorname{Var}}
\newcommand{\Cov}{\operatorname{Cov}}

\newcommand{\KL}{\operatorname{KL}}
\newcommand{\one}{\mathbf{1}}
\newcommand{\xbar}{\bar{x}}
\newcommand{\Sperp}{\widehat{S}_{\perp}}
\newcommand{\snr}{\mathrm{SNR}}
\newcommand{\enaive}{e_{\mathrm{naive}}}
\author{%
  Shuntian Zheng\\ University of Warwick\\ \texttt{shuntian.zheng@warwick.ac.uk} 
}
\date{}

\begin{document}

\maketitle

\begin{abstract}%
Machine learning for radio-frequency (RF) sensing, such as human pose estimation from millimetre-wave radar or Wi-Fi, largely inherits
representations and architectures from computer vision, although RF measurements are produced by a known physical process. We study what
this process implies for learning. We model a window of coherent measurements as a superposition of echoes whose phases are re-drawn by
sub-wavelength motion (speckle), with a temporal coherence that separates a persistent component of relative power $\rho$ from rapidly
decorrelating fluctuations, and we check this structure on raw data from four public datasets. The law of a window then has an exact symmetry
group, whose maximal invariant consists of one \emph{coherent look} and $T-1$ \emph{incoherent looks}, and our results compare learners whose
invariance is smaller or larger than this group. Learners with less invariance incur a cost in samples: without the per-frame phase symmetry,
on the order of $T^2M^2$ samples are needed for $T$ frames and $M$ sensor channels instead of $M^2$, which we prove for kernel and random-feature
methods and, with noisy labels, for all equivariant algorithms including gradient-trained networks. Learners with more invariance incur a cost
in information: the common multi-frame heatmap, which pools per-frame powers, loses a fraction of the Fisher information that tends to one as
$T$ grows, whatever predictor is applied to it, and even the full pooled covariance loses a fraction $(2r+1)/(r(r+1))$ for a scene of effective
rank $r$. Persistent echoes from environments and subjects, finally, make representations that retain the coherent look learnable only at the
rate of the number of training subjects, whereas the incoherent looks are invariant to them. Simulations reproduce the predicted constants,
and on motion-capture-labelled data the multi-frame heatmap is less accurate than the look-aware statistic within recordings, for linear
and nonlinear readouts alike, and than the incoherent looks across subjects, with both differences largely disappearing once the persistent
component is removed.%
\end{abstract}

\begin{keywords}%
sample complexity; invariance; equivariant learning; speckle; radio-frequency sensing; domain generalization%
\end{keywords}

% ==================================================================
\section{Introduction}
\label{sec:intro}

Radio-frequency (RF) sensors such as millimetre-wave (mmWave) radar and commodity Wi-Fi can observe human motion in the dark and without
recording images, which has made RF human sensing an active application of machine learning \cite{zheng2026learn}. The prevailing practice treats RF data much like
visual data: measurements are converted into heatmaps over range, angle and velocity, consecutive frames are stacked or pooled, and a
convolutional or attention-based network is trained on the result \citep{zheng2026doppler,engel2025advanced,mueller2025radproposer}. Such systems
require substantial labelled data and generalize poorly to unseen subjects and environments \citep{wang2025survey,zheng2026physics}, and their design choices,
from the aggregation of frames to the removal of static components, are typically made empirically.

Unlike natural images, RF measurements are generated by a well-understood physical process. This raises three questions that have not been
addressed in learning-theoretic terms: \emph{which statistic of the raw measurements carries the information, how many labelled examples a given
class of learners needs to recover it, and which part of the signal transfers to new subjects and environments.} We answer them for a
stochastic measurement model that is simple enough to analyse and close enough to real data for the answers to be informative.

The starting point is an elementary property of coherent sensing. At each antenna, a radar or Wi-Fi receiver records a complex number whose
magnitude reflects how strongly the scene reflects and whose phase encodes the round-trip distance to each reflector at the scale of the
wavelength, about four millimetres at 77\,GHz. The human body is an extended reflector made of many scattering points, and breathing, balance
and limb motion displace these points by distances comparable to the wavelength. Once the displacement between two frames exceeds a fraction
of the wavelength, the phases of the scattering points are effectively re-drawn, and the measured echo behaves as a random superposition known
as \emph{speckle} \citep{goodman2007speckle}. How quickly this happens depends on the motion and on the frame interval: on the data examined in
this paper, the echo of a standing subject is decorrelated between frames $0.1$\,s apart at 79\,GHz, whereas the fluctuating echo of a held
posture at 60\,GHz retains a coherence of about one half over the same interval (Section~\ref{sec:experiments}). Three structural properties
follow and organize the rest of the paper. The first is a \textbf{speckle symmetry}: the distribution of a frame is invariant to the per-frame
phases, so the information about the body is carried by second-order quantities such as powers and cross-channel correlations rather than by the
raw complex values. The second is the structure of \textbf{looks}: consecutive frames share a persistent component of relative power
$\rho\in[0,1]$, and a window of $T$ frames behaves as one coherent look plus $T-1$ incoherent looks. The third is \textbf{coherent nuisance}:
echoes from the static environment and from subject-specific static structure belong to the persistent component, which separates them from
the fluctuating body echo in a way that a learner can exploit or be misled by.

Together, these properties determine an exact symmetry group of the distribution of a window, and the central theme of the paper is what a
learner gains or loses when its own invariance differs from this group. We formalize the properties within a measurement model whose
second-order structure is a Kronecker product of a temporal coherence matrix and a spatial scene covariance (Section~\ref{sec:model}), and we
derive their consequences for learning. Our contributions are as follows.

\textbf{Looks as the maximal invariant of a window.} We show that a window of $T$ frames decomposes into independent looks given by the
eigenvectors of the temporal coherence matrix, that the law of a window is invariant exactly under the frame mixings that preserve this
decomposition, and that the separated looks form the corresponding maximal invariant and a sufficient statistic (Section~\ref{sec:looks}).
Pooling per-frame powers, which produces the standard multi-frame heatmap, is invariant under all frame mixings, and its effective number of
looks remains bounded as $T$ grows if and only if the temporal coherence has a persistent component.

\textbf{Less invariance costs samples.} Learning the speckle-invariant statistic requires on the order of $2T^2M^2$ samples for real-valued
learners that are only orthogonally equivariant, $T^2M^2$ for complex-valued learners, and $M^2$ for learners that respect the symmetry of the
window, where $M$ is the number of sensor channels (Section~\ref{sec:hierarchy}). The lower bounds hold for kernel and random-feature methods
and, with noisy labels, for every equivariant algorithm, including networks trained by stochastic gradient descent.

\textbf{More invariance costs information.} When $\rho>0$, naive pooling is invariant to frame mixings that change the law of a window and
therefore loses information (Theorem~\ref{thm:tri}). The lost fraction of the Fisher information is $(T-1)\rho^2/(1+(T-1)\rho^2)$ for linear
readouts of the pooled matrix; it tends to one for \emph{every} predictor that uses the pooled beam powers, including deep networks applied to
heatmaps; and it tends to $(2r+1)/(r(r+1))$ for every predictor that uses the full pooled covariance of a scene of effective rank $r$, a value
that remains substantial for the few spatial modes that a human body occupies on a 192-channel radar.

\textbf{Coherent nuisance and cross-subject generalization.} The incoherent looks are exactly invariant to any component that is constant
across the frames of a window, whereas representations retaining the coherent look are estimated at the rate of the number of training
sessions: least squares has an excess risk of order $p/(m-p)$ for $p$ nuisance dimensions and $m$ sessions, and no learner can go below a
Bayes bound that depends on the number of sessions alone (Section~\ref{sec:nuisance}). The analysis
extends to the hardware phase noise of commodity Wi-Fi (Section~\ref{sec:wifi}).

\textbf{Evidence on raw data.} Simulations agree with the predicted thresholds and information losses. On raw data from four public radar and
Wi-Fi datasets, the temporal coherence of the body echo consists of a persistent level and a fluctuating part that decays within about half a
second, and the body occupies few spatial modes. With motion-capture labels and a protocol that separates the two mechanisms, naive pooling is
less accurate than the look-aware statistic within recordings, as the information loss predicts, and than the incoherent looks across subjects,
as the session-rate analysis predicts; both differences largely disappear when the persistent component is removed, the within-recording
difference persists under a nonlinear readout, and no difference appears on a control dataset without a persistent component
(Section~\ref{sec:experiments}). Table~\ref{tab:summary} summarizes the quantitative statements.

\begin{table}[t]
  \caption{Summary of the main statements for $T$ frames, $M$ sensor channels and scenes of effective rank $r$. ``Less'' and ``more'' compare the
invariance of a learner with the symmetry group of a window.}
  \label{tab:summary}
  \vskip 0.05in
  \footnotesize
  \centering
  \setlength{\tabcolsep}{3pt}
  \begin{adjustbox}{max width=\linewidth,center}
  \begin{tabular}{l|l>{\raggedright\arraybackslash}p{6.2cm}}
    \Xhline{1.2pt}
    \toprule
    Learner class & Samples, $\rho=0$ & Persistent component, $\rho>0$ \\
    \midrule
    \multicolumn{3}{l}{\emph{Less invariance}} \\
    \quad Real-valued, $O(2TM)$-equivariant & \textcolor{worst}{$\asymp 2T^2M^2$} (Thms.~\ref{thm:hier},~\ref{thm:fl}) & $\asymp 2(T-1)^2M^2$ for the incoherent share (Thm.~\ref{thm:tri}) \\
    \quad Complex-valued, $U(TM)$-equivariant & $\asymp T^2M^2$ & $\asymp (T-1)^2M^2$ for the incoherent share \\
    \multicolumn{3}{l}{\emph{More invariance if $\rho>0$}} \\
    \quad Naive pooling, $U(T)$-invariant & {\boldmath$\asymp M^2$} & \textcolor{worst}{information loss $\to1$ for pooled beam powers and $\to(2r+1)/(r(r+1))$ for the pooled covariance} \\
    \rowcolor{oursbg}
    \multicolumn{3}{l}{\emph{Exact invariance}} \\
    \rowcolor{oursbg}
    \quad \textbf{Look-aware, {\boldmath$G_\rho$}-invariant} & {\boldmath$\asymp M^2$} & {\boldmath$\asymp 2M^2$}, \textbf{no information loss} \\
    \bottomrule
  \end{tabular}
  \end{adjustbox}
  \par\vspace{2pt}{\scriptsize Sample bounds are exact for span learners (kernel and random-feature methods) and hold up to constants and a factor $\log(1+\snr_y)$ for
all equivariant algorithms with label signal-to-noise ratio $\snr_y$; upper bounds are attained by explicit kernels. Information losses are
fractions of the Fisher information of a window as $T\to\infty$, and $G_\rho$ is the symmetry group of a window
(Proposition~\ref{prop:looks}). Coherent nuisance adds a session-rate term (Thm.~\ref{thm:session}). Shaded: exact invariance; bold: fewest
samples or no information loss; red: most samples or largest information loss.\par}
  \vskip -0.1in
\end{table}

\subsection{Related work}
\label{sec:related}

\emph{Invariance and sample complexity.} The statistical benefit of building symmetries into a learner has been quantified for kernel and
random-feature models \citep{mei2021learning,tahmasebi2023exact} and for equivariant linear models \citep{elesedy2021provably}, and exact
invariances have been studied computationally \citep{soleymani2026efficient}. Lower bounds against learners equivariant to all rotations of the
input go back to \citet{ng2004feature}, and \citet{li2021why} used them to separate convolutional and fully connected networks; \citet{abbe2022nonuniversality} quantified the
cost of symmetry for networks trained by noisy gradient descent. We build on these
tools, but our symmetry groups are derived from the measurement physics, and the persistent component breaks part of the symmetry,
so that a learner can also be invariant to more transformations than the data distribution. The cost is then a loss of information
rather than of sample efficiency, which we quantify with local asymptotic arguments \citep{vandervaart1998asymptotic}. Trade-offs between the
approximate equivariance of a model and that of the data distribution have been studied in general by \citet{petrache2023approximation}; here
both the group and the mismatch are determined by the measurement physics.

\emph{Speckle, looks and random group actions.} Speckle statistics and multi-look averaging are classical in optics and synthetic aperture
radar, where the equivalent number of looks is a standard quality measure \citep{goodman2007speckle,oliver2004understanding}, and estimation
guarantees for multi-look coherent imaging have recently been obtained \citep{chen2025multilook,xing2025minimax}, including reconstruction from
looks with Markov-correlated speckle \citep{chen2026markov}. These analyses concern estimation from
independent looks, whereas we study partially coherent looks and the dependence of sample complexity on the learner. Multireference alignment
and the group action channel concern signals under unknown random transformations, where identifiability can require high-order moments
\citep{perry2019sample,abbe2018estimation}; in our setting the phases act independently on many scatterers, so that frames are approximately
Gaussian and second-order statistics are sufficient.

\emph{RF sensing practice.} Radar pose estimation has used heatmaps \citep{lee2023hupr,zheng2025person}, point clouds \citep{engel2025advanced} and
complex-valued tensors \citep{mueller2025radproposer}. Static clutter is commonly removed by subtracting a temporal mean, as in the moving-target
indication of radar practice \citep{richards2014fundamentals}, and Wi-Fi sensing removes hardware phase offsets by conjugate multiplication or
ratios between antennas \citep{zeng2019farsense,meneghello2022sharp}. Networks that are invariant to complex scaling have been proposed for
complex-valued images \citep{singhal2022codomain}, and the benefit of complex-valued networks for RF data has been reported to be conditional
\citep{kumar2026complex}. Several of our conclusions therefore agree with established practice; the analysis adds a characterization of when
these operations are optimal, what they cost, and how the cost depends on the learner.

% ==================================================================
\section{A measurement model with speckle and partial coherence}
\label{sec:model}

This section introduces the measurement model, states its second-order structure, and summarizes the empirical evidence for it.

\paragraph{From reflectors to frames.} A coherent sensor with $M$ channels, for example the $M$ virtual antennas of a multiple-input
multiple-output radar, observes a reflector in direction $u$ through a known response vector $s(u)\in\CC^M$, called the array manifold. We
write a scene as a finite set of scatterers with directions $u_k$ and powers $p_k$, and collect the scaled responses into
$A_\theta=[\sqrt{p_1}s(u_1),\dots,\sqrt{p_K}s(u_K)]$, where $\theta$ denotes the scene and, in particular, the body configuration to be inferred.
The \emph{scene covariance} $S_\theta=A_\theta A_\theta^H=\sum_kp_k\,s(u_k)s(u_k)^H$ is the quantity a sensor can, at best, recover about the
scene. Range and Doppler dimensions can be included by taking $s$ to be a Kronecker product of the corresponding response vectors; none of the
results below depends on the specific form of $s$ except where stated.

A \emph{window} consists of $T$ consecutive frames $X=(x_1,\dots,x_T)$, $x_t\in\CC^M$, generated as
\begin{equation}\label{eq:model}
x_t=A_\theta c_t+\varepsilon_t,\qquad c_t=\sqrt{\rho}\,h+\sqrt{1-\rho}\,g_t,
\end{equation}
where $h\sim\CN(0,I_K)$ is drawn once per window, $g_t\sim\CN(0,I_K)$ independently for each frame, and $\varepsilon_t\sim\CN(0,\sigma^2I_M)$ is
receiver noise. The complex coefficients $c_t$ encode the speckle: each scatterer contributes with a random amplitude and phase, and the
parameter $\rho\in[0,1]$ is the \emph{inter-frame coherence}, the fraction of each scatterer's coefficient that persists from one frame to the
next. The value $\rho=0$ describes fully re-drawn speckle, and $\rho=1$ describes a scene frozen over the window. We write $P=\trace S_\theta$
and $\snr=P/\sigma^2$.

\begin{assumption}\label{as:model}
The scene $\theta$ is constant within a window; scatterer coefficients are circular complex Gaussian (distributed scatterers); and $\rho$
and $\sigma^2$ are known whenever a Bayes-optimal procedure is invoked.
\end{assumption}

The Gaussian form of the coefficients is the standard model of fully developed speckle \citep{goodman2007speckle}, and the assumption of a
constant scene restricts the analysis to windows that are short compared with the time scale of posture changes. The following lemma shows
that the model has a particularly simple second-order structure.

\begin{lemma}[Kronecker--Gaussian structure]\label{lem:gauss}
Under \eqref{eq:model}, $\operatorname{vec}(X)=(x_1;\dots;x_T)\sim\CN\big(0,\,J_\rho\otimes S_\theta+\sigma^2I_{TM}\big)$ with
$J_\rho=(1-\rho)I_T+\rho\one\one^\top$. In particular, $\EE[X\mid\theta]=0$, and the law of $X$ is invariant to multiplication of $X$ by any
common phase $e^{j\phi}$.
\end{lemma}

Lemma~\ref{lem:gauss} expresses the first anchor of the paper in formal terms. Because a window is a centred Gaussian vector, its law, and
hence all information about $\theta$, is determined by its second-order statistics, and any procedure that averages raw complex values before
forming such statistics discards information. The temporal factor $J_\rho$ carries the second anchor, the coherence between frames, which
Section~\ref{sec:looks} turns into the look decomposition.

\paragraph{Temporal coherence beyond a single parameter.} The coefficient model in \eqref{eq:model} assigns the same correlation $\rho$ to every
pair of frames. More generally, if $\EE[c_tc_s^H]=K_{ts}I_K$ for a \emph{temporal coherence matrix} $K\succeq0$ with unit diagonal, the argument of
Lemma~\ref{lem:gauss} gives $\operatorname{vec}(X)\sim\CN(0,K\otimes S_\theta+\sigma^2I_{TM})$. The form that is relevant for human motion has two
time scales,
\begin{equation}\label{eq:twoscale}
K=\rho\,\one\one^\top+(1-\rho)R,
\end{equation}
where $\rho$ is the relative power of a \emph{persistent component}, which does not change over the window, and $R$ is the correlation matrix of
a \emph{fluctuating component} whose correlation decays within a coherence time. When the frame interval exceeds this coherence time, $R\approx I$
and $K\approx J_\rho$, which is the case analysed in most of the paper; the statements of Section~\ref{sec:looks} are given for general $K$, and
we indicate where a slowly decaying $R$ changes the conclusions.

\paragraph{Empirical support.} On raw measurements from four public radar and Wi-Fi datasets (Section~\ref{sec:experiments}), the radar
hardware is phase-coherent between frames, and the temporal coherence of the body echo has the two-time-scale form \eqref{eq:twoscale}. Where
static reflectors share the range cells of the body, the coherence of the raw measurements stays at a level between $0.46$ and $0.68$ from
$0.1$\,s to $5$\,s, which is the persistent component; after the recording mean is removed, the remaining coherence decays to near zero within
about half a second, except for postures held over several seconds (Table~\ref{tab:physics}). In quasi-static windows the amplitude statistics
are close to those of circular Gaussian speckle. The persistent level depends on the scene and on the activity, so $\rho$ is best regarded as a
property of the measurement situation rather than as a fixed constant.

\paragraph{Learning problem.} A learner receives $n$ labelled windows $(X_i,y_i)$ and outputs a predictor $\hat f$. Labels are functions of
the scene, possibly with noise, and performance is measured by the squared risk $\|\hat f-f^\star\|^2=\EE(\hat f(X)-f^\star(X))^2$ relative
to a target function $f^\star$. When a target in the class of statistics computable from the data is needed, we use second-order
statistics of the form $f_Q(X)=\frac1T\sum_tx_t^HQx_t$ with a Hermitian matrix $Q$, which includes beam powers and, for small differences
between two scenes, the log-likelihood ratio (Lemma~\ref{lem:localbayes}).

% ==================================================================
\section{Looks: what a window of frames contains}
\label{sec:looks}

We now determine which statistic of a window carries the information about $\theta$, which transformations of a window leave its law
unchanged, and what common forms of temporal pooling retain. The intuition is that the persistent part of the coefficients is shared by all
frames, whereas the fluctuating parts are independent or only weakly correlated, so that a change of basis in time separates the two. A unitary
matrix $V\in U(T)$ acts on a window by \emph{frame mixing}, $x_t\mapsto\sum_sV_{ts}x_s$, which maps the covariance $K\otimes S_\theta+\sigma^2I$ to
$VKV^H\otimes S_\theta+\sigma^2I$. The law of a window is therefore invariant exactly under the group $G_K=\{V\in U(T):VK=KV\}$, which we call the
\emph{symmetry group of the window}. Per-frame phase rotations and permutations of frames are frame mixings, and they belong to $G_K$ when
$K=I$.

\begin{proposition}[Look decomposition, symmetry and sufficiency]\label{prop:looks}
Let $K=\sum_j\kappa_ju_ju_j^H$ be an eigendecomposition with orthonormal $u_j$, and let $y_j=\sum_t\bar u_{jt}x_t$. The vectors $y_0,\dots,y_{T-1}$
are independent with $y_j\sim\CN(0,\kappa_jS_\theta+\sigma^2I)$. For each distinct eigenvalue $\kappa$, let $\Sigma_\kappa=\sum_{j:\kappa_j=\kappa}y_jy_j^H$.
The collection $(\Sigma_\kappa)_\kappa$ is a maximal invariant of $G_K$ and a sufficient statistic for $\theta$. For $K=J_\rho$ with $\rho\in(0,1)$,
the eigenvalues are $1-\rho+\rho T$ on $\one/\sqrt T$ and $1-\rho$ on its orthogonal complement, $G_K$ is isomorphic to $U(1)\times U(T-1)$, and the
maximal invariant is the pair $\big(T\xbar\xbar^H,\Sperp\big)$ with $\xbar=\frac1T\sum_tx_t$ and $\Sperp=\sum_t(x_t-\xbar)(x_t-\xbar)^H$. For $\rho=0$,
$G_K=U(T)$ and the maximal invariant is $\sum_tx_tx_t^H$.
\end{proposition}

A \emph{maximal invariant} of a group is a statistic that is unchanged by every element of the group and that distinguishes any two inputs
not related by a group element, so that every invariant function is a function of it. We call $y_0=\sqrt T\,\xbar$ the \emph{coherent look} and
the remaining vectors the \emph{incoherent looks}. The coherent look concentrates the persistent part of the signal and gains power linearly
in $T$, whereas each incoherent look is an independent replica with the reduced scene power $(1-\rho)P$. The statistic $\Sperp$ is the sample
covariance of the frames after removing their temporal mean, so that, in practice, the incoherent looks are obtained by \emph{cross-frame
de-meaning}. Three representations of a window are used throughout the paper. \emph{Pool-then-power} forms $\xbar$ before any nonlinearity
and retains only the coherent look. \emph{Naive pooling} averages per-frame second-order quantities into the \emph{pooled matrix}
$N=\frac1T\sum_tx_tx_t^H$, whose diagonal in a beam basis is the common multi-frame heatmap; $N$ is the maximal invariant of the whole group
$U(T)$ and is therefore unchanged by frame mixings that alter the law when $\rho>0$. The \emph{look-aware} statistic keeps $T\xbar\xbar^H$ and
$\Sperp$ separately and is the maximal invariant of $G_{J_\rho}$, which we abbreviate as $G_\rho$. The next proposition compares the three
representations.

\begin{proposition}[Order of aggregation]\label{prop:order}
\begin{enumerate}
\item[(a)] Let $K=I$ and let $R_n$ denote the Bayes risk, for a given prior on $\theta$ and a given loss, based on $n$ independent frames. For any
$W\in\CC^{r\times T}$ of rank $r'$ and any measurable $\psi$, the Bayes risk based on $\psi(WX^\top)$ is at least $R_{r'}$, where $X=(x_1,\dots,x_T)\in\CC^{M\times T}$. In particular, no
pool-then-power representation ($r'=1$) has a Bayes risk below $R_1$, for any $T$.
\item[(b)] For $w\in\CC^M$ with $a=w^HS_\theta w$ and $b=\sigma^2\|w\|^2$, the pooled power $I_T=\frac1T\sum_t|w^Hx_t|^2$ has the effective number
of looks
\[
N_{\mathrm{eff}}=\frac{(\EE I_T)^2}{\Var(I_T)}=\frac{T^2(a+b)^2}{\|aK+bI\|_F^2},\qquad\text{which equals}\quad\frac{T}{1+(T-1)\rho^2a^2/(a+b)^2}\quad\text{for }K=J_\rho .
\]
For a stationary coherence $K_{ts}=k(t-s)$, $N_{\mathrm{eff}}\to\infty$ as $T\to\infty$ if and only if the spectral measure of $k$ has no atoms.
Under \eqref{eq:twoscale} with $\rho>0$, the persistent component is an atom at frequency zero, and $N_{\mathrm{eff}}\le(1+b/a)^2/\rho^2$ for all
$T$. For $K=J_\rho$ with $\rho>0$, the pooled matrix $N$ converges to a random limit that depends on $h$, whereas
$\Sperp/(T-1)\to(1-\rho)S_\theta+\sigma^2I$ almost surely.
\end{enumerate}
\end{proposition}

Proposition~\ref{prop:order} shows that the order of the two operations that every multi-frame pipeline performs, a temporal aggregation and a
nonlinearity, is not a matter of implementation. Aggregating complex values first reduces $T$ frames to one look regardless of $T$. Aggregating
powers without separating the looks treats the two components of \eqref{eq:twoscale} differently: a fluctuating component whose correlation
decays over time reduces the effective number of looks by a constant factor, whereas \textbf{a persistent component bounds the effective
number of looks for all $T$}, at about $1/\rho^2$. It is therefore the persistent component, rather than the specific form of $J_\rho$, that
makes naive pooling inconsistent. The look-aware statistic avoids both losses, and it is the reference against which the learners of the next
section are compared. Proofs of this section are given in Appendix~\ref{app:looks}.

% ==================================================================
\section{Less and more invariance: sample complexity and information loss}
\label{sec:hierarchy}

Section~\ref{sec:looks} identified the statistic that a learner should compute and the group under which a window is invariant. We now ask
what a learner gains or loses when its own invariance differs from this group. A learner with \emph{less} invariance has to discover the
symmetry from labelled data, which costs samples; a learner with \emph{more} invariance cannot distinguish inputs that the data distribution
distinguishes, which costs information. We compare four classes. A learner that receives the real and imaginary parts of all $TM$ measurements
and treats them as generic real features, as a fully connected network with Gaussian initialization does, is equivariant to the orthogonal group
$O(2TM)$. A complex-valued learner that respects complex linearity is equivariant to the unitary group $U(TM)$. A \emph{speckle-invariant}
learner operates on the pooled matrix $N$, the maximal invariant of frame mixing by $U(T)$; this group contains the per-frame phase rotations
and the permutations of frames, and it coincides with the symmetry group of a window when $\rho=0$. A \emph{look-aware} learner operates on
$(T\xbar\xbar^H,\Sperp)$, the maximal invariant of $G_\rho$. For $\rho=0$ the last two classes coincide and the first two have less invariance
than the window; for $\rho>0$ the speckle-invariant learner, which then amounts to naive pooling, has more.

\subsection{Diffuse scenes and independent frames}

We first take $\rho=0$ and a \emph{diffuse} scene, $S_\theta\propto I$, in which the measurements are isotropic complex Gaussian vectors. This
is the classical rich-scattering model of wireless channels and makes the symmetries of the input distribution exact. Following the
equivariance argument of \citet{ng2004feature} and \citet{li2021why}, the error of an equivariant learner on a target is equal to its average
error over all rotated versions of the target, and Schur's lemma converts this average into a dimension count. We call a learner a \emph{span
learner} if its predictor lies in the span of $n$ functions that are determined equivariantly by the training inputs alone, without
use of the labels, with any internal randomness drawn from a $G$-invariant law; kernel ridge regression
with any regularization, kernel interpolation, Gaussian-process posterior means and random-feature models fall into this class.

\begin{lemma}[Orbit-dimension bound]\label{lem:orbit}
Let a compact group $G$ act orthogonally on the input space, let the input law $\mu$ be $G$-invariant, and let $V=H_1\oplus\dots\oplus H_r$ be a
$G$-invariant subspace of $L^2(\mu)$ consisting of pairwise non-isomorphic, non-trivial irreducible subspaces of dimensions $D_i$. For every
$G$-equivariant span learner with $n$ samples and every target $f^\star$,
\[
\EE\|\hat f-f^\star\|^2\;\ge\;\sum_i\|P_{H_i}f^\star\|^2-n\max_i\frac{\|P_{H_i}f^\star\|^2}{D_i}.
\]
\end{lemma}

The lemma reduces the lower bound to identifying the irreducible subspace that contains the target under each symmetry group. For the
second-order target $f_Q$ with a traceless $Q$, this subspace consists of traceless symmetric matrices for $O(2TM)$, traceless Hermitian
matrices for $U(TM)$, and traceless Hermitian $M\times M$ matrices for unitary transformations of the channels.

\begin{theorem}[Sample-complexity hierarchy for span learners]\label{thm:hier}
Let $\rho=0$, $\operatorname{vec}X\sim\sqrt s\,\CN(0,I_{TM})$ with a random scale $s$, and $f^\star=f_Q$ with $\trace Q=0$. Let $n_\epsilon$ be the
number of samples needed to reach $\EE\|\hat f-f^\star\|^2\le\epsilon\|f^\star\|^2$. Then
\[
n_\epsilon\ \ge\ (1-\epsilon)\big(TM(2TM+1)-1\big),\qquad n_\epsilon\ \ge\ (1-\epsilon)\big((TM)^2-1\big),\qquad n_\epsilon\ \ge\ (1-\epsilon)(M^2-1)
\]
for $O(2TM)$-equivariant, $U(TM)$-equivariant and channel-unitary speckle-invariant span learners, respectively. Each bound is attained, up to
lower-order terms, by noiseless minimum-norm interpolation with the kernels $(1+\langle\xi,\xi'\rangle/2TM)^2$ on the real coordinates,
$1+|x^Hx'|^2$, and $1+\langle\frac1T\sum_tx_tx_t^H,\frac1T\sum_tx'_tx_t'^H\rangle$, respectively.
\end{theorem}

The hierarchy separates two distinct sources of sample cost. Respecting complex linearity halves the requirement, because a complex-valued
learner no longer needs to discover the pairing of real and imaginary parts. The remaining factor $T^2$ is removed only by respecting the
symmetry of the window, which contains the per-frame phase rotations and the permutations of frames and which a complex-valued
architecture does not respect by itself. This offers one
explanation for the conditional benefit of complex-valued networks reported in practice \citep{kumar2026complex}.

Span learners cannot adapt their features to the data; with noisy labels, an information-theoretic argument extends the bound to every
equivariant algorithm, including feature-learning networks. We use a \emph{beam-contrast} target, $Q=V\operatorname{diag}(I_{M/2},-I_{M/2})V^H$ for a unitary $V$, which compares the received power in two halves of the beam space, and
labels $y=f_Q(X)+\zeta$ with Gaussian noise of variance $\|f_Q\|^2/\snr_y$.

\begin{theorem}[Lower bound for equivariant algorithms]\label{thm:fl}
Let $\mathcal A$ be a possibly randomized learning algorithm that is $G$-equivariant, that is, $\mathcal A(gS)$ has the same law as
$\mathcal A(S)\circ g^{-1}$. If
\[
n\ \le\ \frac{m_G-2\log2}{\log(1+\snr_y)},\qquad m_G=T^2M^2,\ \ T^2M^2/4,\ \ M^2/4
\]
for $G=O(2TM)$, $U(TM)$ and the channel-unitary group, respectively, then $\EE\|\mathcal A(S)-f_Q\|^2\ge\frac{c_0^2}{4}\|f_Q\|^2$ for an absolute
constant $c_0>0$ and every unitary $V$.
\end{theorem}

Stochastic gradient descent with momentum, weight decay and any step-size schedule, applied to a network whose input enters through a fully
connected first layer with Gaussian initialization, is $O(2TM)$-equivariant; complex-valued networks with a complex Gaussian first layer and
Wirtinger gradients are $U(TM)$-equivariant. Theorem~\ref{thm:fl} therefore covers gradient-trained networks beyond the lazy regime.
Coordinate-wise adaptive optimizers such as Adam are not equivariant and are not covered by the theorem; Section~\ref{sec:experiments}
examines them empirically.

\subsection{Partially coherent frames: less and more invariance}

When $\rho>0$ the symmetry group shrinks from $U(T)$ to $G_\rho\cong U(1)\times U(T-1)$, which acts separately on the coherent subspace
$E_\parallel$, of real dimension $2M$, and on the incoherent subspace $E_\perp$, of real dimension $2(T-1)M$. Both kinds of misspecification now
occur: generic learners still have less invariance than the window, and naive pooling has more. To compare them on a common scale, we consider
two nearby scenes $S_\pm=I\pm\epsilon\Delta$ with a traceless Hermitian $\Delta$ and write $\lambda_\parallel=1-\rho+\rho T+\sigma^2$ and
$\lambda_\perp=1-\rho+\sigma^2$ for the powers of the two kinds of look.

\begin{lemma}[Local Bayes statistic]\label{lem:localbayes}
The log-likelihood ratio between $S_+$ and $S_-$ equals $2\epsilon f_\Delta(X)+O(\epsilon^2)$ with
\[
f_\Delta(X)=a\,y_0^H\Delta y_0+b\sum_{j\ge1}y_j^H\Delta y_j,\qquad a=\frac{\lambda_\parallel-\sigma^2}{\lambda_\parallel^2},\quad b=\frac{\lambda_\perp-\sigma^2}{\lambda_\perp^2},
\]
and $f_\Delta$ is the score of the window in the direction $\Delta$ at $S=I$. Its two components are uncorrelated, with variances
$a^2v_\parallel\|\Delta\|_F^2$ and $b^2v_\perp\|\Delta\|_F^2$ for $v_\parallel=\lambda_\parallel^2$ and $v_\perp=(T-1)\lambda_\perp^2$, and the incoherent component
carries the fraction $\pi_\perp=b^2v_\perp/(a^2v_\parallel+b^2v_\perp)$ of the variance, which equals $(T-1)/T$ in the noiseless limit.
\end{lemma}

The local Bayes statistic provides a common scale for representations. For a statistic $Z$ of the window, we define the \emph{information loss}
\[
\ell_Z(\Delta)=\min_\psi\frac{\EE\big(\psi(Z)-f_\Delta\big)^2}{\EE f_\Delta^2},
\]
the smallest relative error with which a measurable function of $Z$ approximates $f_\Delta$, and we write $\ell_Z^{\mathrm{lin}}$ when $\psi$ is
restricted to affine functions. Because $f_\Delta$ is the score, $\ell_Z(\Delta)=1-I_Z(\Delta)/I_X(\Delta)$, where $I_Z$ and $I_X$ denote the
Fisher information of $Z$ and of the whole window in the direction $\Delta$ (Lemma~\ref{lem:infoloss} in Appendix~\ref{app:hierarchy}). The
information loss is therefore both an approximation error, which bounds the risk of every learner that only sees $Z$ when the target is
$f_\Delta$, and the lost fraction of the Fisher information, which bounds the asymptotic precision of every estimator of the scene that is based
on $Z$. A representation with $\ell_Z=0$ loses nothing, and one with $\ell_Z$ close to one is nearly uninformative about $\Delta$.

\begin{theorem}[Less and more invariance under partial coherence]\label{thm:tri}
Let $\rho\in(0,1)$ and let the target be $f_\Delta$.
\begin{enumerate}
\item[(i)] \emph{Exact invariance.} The look-aware class, linear in $(T\xbar\xbar^H,\Sperp)$, contains $f_\Delta$, so that its information loss is
zero, and noiseless interpolation recovers $f_\Delta$ once $n\ge2M^2+1$.
\item[(ii)] \emph{More invariance.} Naive pooling loses information in each of the following senses.
\begin{enumerate}
\item[(a)] For affine readouts of the pooled matrix,
$\ell^{\mathrm{lin}}_N=\enaive=\frac{(a-b)^2v_\parallel v_\perp}{(v_\parallel+v_\perp)(a^2v_\parallel+b^2v_\perp)}$. In the noiseless limit,
$\enaive=\frac{(T-1)\rho^2}{1+(T-1)\rho^2}=1-\frac{N_{\mathrm{eff}}}{T}$, which equals $1/2$ at $T=1+\rho^{-2}$ and tends to one as $T\to\infty$.
\item[(b)] Let $p=(w_k^HNw_k)_{k\le M}$ be the pooled beam powers for an orthonormal basis $(w_k)$ of $\CC^M$, and let $\delta$ be the fraction of
$\|\Delta\|_F^2$ on the diagonal of $(w_k^H\Delta w_l)_{kl}$. Every function of $p$ satisfies $\ell_p=1-\delta+\delta\,e_{\mathrm{pow}}(\rho,T)$, where
$e_{\mathrm{pow}}\le\enaive$ is given by \eqref{eq:epow} in the appendix and $e_{\mathrm{pow}}\to1$ as $T\to\infty$.
\item[(c)] Let $\sigma=0$, let the scene be diffuse within an $r$-dimensional subspace $U$ with $r\ge2$, that is, $S=P_U$, and let $\Delta$ be
supported on $U$. With the information loss defined as above at the base scene $P_U$, every function of $N$ satisfies
$\lim_{T\to\infty}\ell_N(\Delta)=\frac{2r+1}{r(r+1)}$.
\end{enumerate}
\item[(iii)] \emph{Less invariance.} Every $O(2TM)$-equivariant span learner satisfies
$\EE\|\hat f-f_\Delta\|^2\ge\pi_\perp\big(1-n/D_\perp\big)\|f_\Delta\|^2$ with $D_\perp=(T-1)M(2(T-1)M+1)-1$, every $U(TM)$-equivariant span learner
satisfies the same bound with $D_\perp=(T-1)^2M^2-1$, and the analogue of Theorem~\ref{thm:fl} holds for the incoherent share with
$m_G=(T-1)^2M^2$ and $(T-1)^2M^2/4$, respectively.
\end{enumerate}
\end{theorem}

Theorem~\ref{thm:tri} shows that partial coherence penalizes a misspecified invariance in both directions. Generic learners still pay a cost
quadratic in $T-1$ to discover the incoherent looks, as in Section~\ref{sec:hierarchy}. Naive pooling is cheap to learn, but its invariance to
all frame mixings merges the coherent look with the incoherent ones, and the three parts of (ii) show that the resulting loss is not an artefact
of a particular readout. Part (a) gives the exact loss of linear heads. Part (b) concerns the multi-frame heatmap, which keeps only the pooled
beam powers: \textbf{its information loss tends to one as $T$ grows, whatever predictor is applied to it}, including a deep network. The reason
is that the power of the coherent look in each beam is a single random draw, which cannot be separated from the pooled power of the incoherent
looks. Part (c) shows that keeping the full pooled covariance reduces the loss but does not remove it. The coherent look appears in $N$ as a
random rank-one component that can be located from the spectrum of $N$, but perturbations of the scene along the $2r-1$ tangent directions of
this component remain confounded with it. The residual loss is small for scenes that are diffuse over many channels and substantial when the
body occupies few spatial modes: for effective ranks between three and six it lies between $0.58$ and $0.31$, and Section~\ref{sec:experiments}
reports effective ranks in this range on a 192-channel radar. The losses are also large at realistic operating points: for the persistent
coherence of $0.6$ to $0.7$ measured on the raw static component of mmRadPose and a window of eight frames, the linear loss in (a) lies between
$0.72$ and $0.77$. For a general coherence matrix, the loss of linear readouts is $1-N_{\mathrm{eff}}/T$ in the noiseless limit
(Remark~\ref{rem:generalK} in the appendix), so that a fluctuating component with decaying correlation causes a constant loss and a persistent
component a loss that tends to one. Only the look-aware statistic is both efficient to learn and free of information loss.

\subsection{Proof overview}

Equivariance of the learner and invariance of the input law make the risk identical for every target in the orbit of $f^\star$, so that
$f^\star$ may be replaced by a random element of its orbit. For span learners, Schur's lemma shows that the orbit covariance is a multiple of the
identity on each irreducible subspace, so that an $n$-dimensional span captures at most a fraction $n/D$ of the target's variance. For general
algorithms, the orbit of the beam-contrast target is a Grassmann manifold containing $e^{m_G}$ well-separated targets
\citep{szarek1982nets,pajor1998metric}, each noisy label carries at most $\frac12\log(1+\snr_y)$ nats about the target, and Fano's inequality
concludes. Part (iii) of Theorem~\ref{thm:tri} applies the same argument to $O(E_\parallel)\times O(E_\perp)$ and to its unitary analogue. The
information losses in part (ii) rest on the identity $\ell_Z=1-I_Z/I_X$, which holds because the conditional expectation of the score given $Z$
is the score of $Z$. Part (a) projects $f_\Delta$ onto the functions $\trace(QN)$. For part (b), per-beam phase rotations leave both the pooled
powers and the law unchanged, so that off-diagonal terms cannot be predicted and the beams decouple; within a beam, the power of the coherent
look is an exponential variable observed through additive noise of vanishing relative size, and the van Trees inequality bounds its posterior
variance from below. For part (c), a local asymptotic normality argument shows that, at the scale $\epsilon\asymp T^{-1/2}$, the coherent look
acts as an unknown rank-one component whose tangent space absorbs the corresponding part of $\Delta$, and averaging over its direction gives the
constant. Complete proofs, and a weaker bound for structured scenes, are given in Appendix~\ref{app:hierarchy}.

% ==================================================================
\section{Coherent nuisance and cross-subject generalization}
\label{sec:nuisance}

Real data are collected in sessions, each with its own subject and environment, and a learner is evaluated on new sessions. The persistent
component of \eqref{eq:twoscale} contains two kinds of echo with different roles. Part of it is the static body, whose persistent echo carries
information about the posture. The rest consists of static reflectors in the room and of subject-specific static structure, such as body shape,
clothing and placement, which are perfectly coherent over a window, that is, scatterers with $\rho=1$ in the notation of \eqref{eq:model}, but
which vary between sessions. The look structure therefore also governs generalization across sessions.

\paragraph{Sessions.} A window from session $i$ in environment $e$ is modelled as $x_t=b_e+c_i+d_t+n_t$, where $b_e$ is a coherent environment
term, $c_i$ is a coherent session term, $d_t$ is the body speckle of \eqref{eq:model}, and $n_t$ is noise. The terms $b_e$ and $c_i$ are constant
over the frames of a window and vary between environments and sessions.

\begin{proposition}[Exact invariance of the incoherent looks]\label{prop:envinv}
For any $v\in\CC^M$ added to every frame of a window, $\Sperp$ is unchanged, whereas the coherent look shifts by $\sqrt T\,v$. Consequently, if the
conditional law of the body and noise terms $(d_t+n_t)_{t\le T}$ given the label is the same in all sessions and environments, then every
function of $\Sperp$ has the same joint law with the label in all of them.
\end{proposition}

Proposition~\ref{prop:envinv} specifies what the incoherent looks are invariant to: additive persistent terms of any form. It does not cover
changes of the body echo itself, such as differences in the scene covariance $S_\theta$ between subjects or multipath that moves with the body,
which affect every representation. The invariance also has a price, because the coherent look contains the persistent part of the body echo
as well as the nuisance. Whether this price is worth paying depends on how well a learner can separate the two, and the next result shows that
this separation is learned at the rate of the number of sessions rather than the number of windows, by every learner.

\begin{theorem}[Coherent features are learned at the session rate]\label{thm:session}
Consider $m$ training sessions with $r$ windows each. Let each window have incoherent features $\phi\sim\mathcal N(0,I_q)$, independent across
windows, and coherent features $\psi_i\sim\mathcal N(0,\tau^2I_p)$ that are constant within session $i$. Let the labels be
$y=\beta^\top\phi+\gamma^\top\psi_i+u_i+\varepsilon$, where $s=\tau^2\|\gamma\|^2$ is the label variance explained by the coherent features, $u_i$ is a
session effect of variance $v_b$, and $\varepsilon$ is a within-session term of variance $v_w$, and set $\bar v=v_b+v_w/r$. On a new session, up to
terms of order $q/(mr)$:
\begin{enumerate}
\item[(a)] least squares on $\phi$ has risk $s+v_b+v_w$, so that the coherent signal is lost;
\item[(b)] least squares on $(\phi,\psi)$ has risk $v_b+v_w+\bar v\,\frac{p}{m-p-1}$ for $p<m-1$, and the minimum-norm interpolator has risk
$v_b+v_w+s\,(1-\frac mp)+\bar v\,\frac{m}{p-m-1}$ for $p>m+1$;
\item[(c)] if $\gamma\sim\mathcal N(0,\frac{s}{p\tau^2}I_p)$, every predictor has expected risk at least $v_b+v_w+B_p(m)$ with
$B_p(m)=\EE\trace\big((Z^\top Z/\bar v+(p/s)I_p)^{-1}\big)$ for a standard Gaussian $Z\in\RR^{m\times p}$. This bound is attained by ridge regression on
$\psi$ with a matched penalty, is non-increasing in $m$, equals $s$ at $m=0$, behaves as $s-\frac mp\frac{s^2}{s+\bar v}$ for $m\ll p$ and as $\bar v\,p/m$
for $m\gg p$, and depends on $r$ only through $\bar v\ge v_b$;
\item[(d)] if $s=0$, every predictor that uses $\psi$ alone has risk at least the prior risk $\Var(y)$.
\end{enumerate}
\end{theorem}

Part (c) is the sense in which the rate is a property of the problem rather than of a particular estimator: the coherent coefficients are
identified only through the $m$ session means, and no learner, including a well-tuned ridge regression, can reduce the excess risk below
$B_p(m)$, however many windows each session contains. The trade-off between the signal and the nuisance in the coherent look then takes an
explicit form.

\begin{corollary}[When to retain the coherent look]\label{cor:keepcoh}
In the setting of Theorem~\ref{thm:session}, least squares that retains the coherent features has a lower cross-session risk than least squares on
the incoherent features alone if and only if $s>\bar v\,p/(m-p-1)$, that is, if and only if $m>p\,(1+\bar v/s)+1$, up to terms of order $q/(mr)$.
\end{corollary}

Within a session, by contrast, the persistent terms are fixed and are estimated from all windows of that session, so that retaining the
coherent look is beneficial there. Corollary~\ref{cor:keepcoh} therefore predicts a reversal that can be tested directly: the look-aware statistic
should outperform the incoherent looks when training and test windows come from the same sessions, and the order should be reversed across
subjects when the number of training subjects is small compared with the nuisance dimension $p$. Theorem~\ref{thm:session}(c) further predicts
that representations retaining the coherent look improve steadily as subjects are added, whereas representations built from the incoherent
looks, including those obtained by removing the mean over the chirps within a frame, depend only weakly on the number of subjects. Proofs are
given in Appendix~\ref{app:nuisance}.

% ==================================================================
\section{Hardware phase: commodity Wi-Fi}
\label{sec:wifi}

A coherent radar adds no phase noise of its own, because its transmitter and receiver share one oscillator. Commodity Wi-Fi does: carrier-frequency
offset multiplies each packet by a random common phase, and timing offset adds a random linear phase across subcarriers. This creates a second,
\emph{hardware} symmetry on top of the speckle symmetry. We state its consequences for $M$ receive channels; the subcarrier dimension and the
proofs are given in Appendix~\ref{app:wifi}.

\begin{proposition}[Hardware phase group]\label{prop:hw}
Let each packet be $x_t=e^{j\phi_t}z_t+n_t$ with independent uniform phases $\phi_t$.
\begin{enumerate}
\item[(a)] The outer product $x_tx_t^H$ is a maximal invariant of the per-packet phase, and the conjugate product with a reference antenna,
$x_t\bar x_{t,r}$, determines it whenever $x_{t,r}\neq0$; elementwise power is invariant but not maximal. The coherent look of
Proposition~\ref{prop:looks} is not invariant, so that only per-packet second-order statistics are available.
\item[(b)] For $x_t\sim\CN(0,I_M)$ and a unitarily invariant traceless target $f_Q$, a predictor that is linear in features spanning
$\{\langle A,x_tx_t^H\rangle:A\in V\}$ captures, in expectation, the fraction $\big(\dim V-\|P_VI\|_F^2/M\big)/(M^2-1)$ of $\Var f_Q$ for any
number of samples. This equals $1/(M+1)$ for elementwise power, $(2M-1-1/M)/(M^2-1)\approx2/(M+1)$ for conjugate multiplication with one
reference, and one for the full outer product.
\item[(c)] If $z_t=\sqrt{K_s}s_0+d_t$ contains a static path $s_0$, then aligning each packet to the phase of $s_0$ and removing the static path
recovers $d_t$ up to the loss of one real dimension per packet as $K_s\to\infty$, which restores the coherent look of
Proposition~\ref{prop:looks}.
\end{enumerate}
\end{proposition}

Conjugate multiplication thus loses no information, yet it is poorly aligned with the sufficient statistic for shallow readouts, because the
outer product is a rational function of its entries; as in Section~\ref{sec:hierarchy}, the cost is shifted to the learner. Part (c) offers a
group-theoretic reading of the observation that line-of-sight paths aid Wi-Fi sensing: a strong static path acts as a phase reference and
returns Wi-Fi measurements to the coherent setting of the radar.

% ==================================================================
\section{Experiments}
\label{sec:experiments}

The experiments serve three purposes, in order: to check the theoretical statements where the model holds exactly, to test the model on raw
measurements, and to test the predictions that matter for learning on real data with accurate labels. Implementation details and additional
results are given in Appendix~\ref{app:data}.

\subsection{Synthetic validation}

Table~\ref{tab:synth} compares the main quantitative predictions with simulations of the model of Section~\ref{sec:model}. The lower bound
of Theorem~\ref{thm:hier} for complex-valued learners is attained by minimum-norm interpolation with the complex kernel, and the
speckle-invariant kernel recovers the target exactly from $M^2+1$ samples. For networks with two hidden layers, Gaussian initialization and
stochastic gradient descent, the number of samples needed to reach a relative excess risk of $0.5$ grows approximately as $T^{2.42\pm0.07}$ (mean and
standard deviation over three seeds) for $\rho=0$, whereas the speckle-invariant least-squares learner requires about the same number of samples for every $T$. For $\rho=0.3$ we measure
the sample requirement at the relative error $\pi_\perp/2$, a target chosen so that the factor $1-\epsilon/\pi_\perp$ in
Theorem~\ref{thm:tri}(iii) equals $1/2$ for every $T$; span learners then need at least $D_\perp/2$ samples. The complex kernel respects this bound
at every $T$, and the requirement of stochastic gradient descent, divided by $m_G=(T-1)^2M^2$, settles between $32$ and $36$ for $T\in\{4,8\}$; at
$T=2$ the coherent look carries half of the target and dominates the requirement. The three information losses of Theorem~\ref{thm:tri}(ii) are reproduced by a least-squares readout of the pooled matrix, by
nonparametric regression on the pooled beam power, and by a spectral estimator that subtracts the leading rank-one component of the pooled
covariance; the last estimator attains the limit in part (c), which is therefore tight. The session-rate excess risks of
Theorem~\ref{thm:session}, including the Bayes bound of part (c), are reproduced within a few percent. Networks trained with Adam, which Theorem~\ref{thm:fl} does not cover, show a
similar growth of the sample requirement, including for a target aligned with the coordinate axes.

\begin{table}[t]
  \caption{Theoretical predictions and simulations of the measurement model. Relative errors and losses are normalized by the target variance;
the growth exponent is a least-squares slope on a log--log scale over $T\in\{1,2,4,8\}$, and $m_G=(T-1)^2M^2$. The session-rate
predictions use $\bar v=1.02$, and the Bayes bound is attained by ridge regression with the matched penalty. Losses are
noiseless; the prediction for the pooled beam power is a numerical evaluation of \eqref{eq:epow}, and the last loss is simulated with the
spectral estimator at $T=512$ and $\rho=0.3$ (Appendix~\ref{app:data}).}
  \label{tab:synth}
  \vskip 0.05in
  \footnotesize
  \centering
  \setlength{\tabcolsep}{3pt}
  \begin{adjustbox}{max width=\linewidth,center}
  \begin{tabular}{l|ll}
    \Xhline{1.2pt}
    \toprule
    Quantity & Prediction & Simulation \\
    \midrule
    \multicolumn{3}{l}{\emph{Sample complexity, $\rho=0$}} \\
    \quad Complex kernel, relative error at $n=64$ / $128$ ($T=M=4$) & $\ge0.749$ / $\ge0.498$ & $0.743\pm0.009$ / $0.498\pm0.010$ \\
    \quad Speckle-invariant kernel, samples for exact recovery ($M=4$) & $M^2+1=17$ & $17$ \\
    \quad SGD network, growth of sample requirement in $T$ & $T^2$ & $T^{2.42\pm0.07}$ (Adam: $T^{1.81\pm0.08}$) \\
    \multicolumn{3}{l}{\emph{Sample complexity, $\rho=0.3$: samples to reach $\pi_\perp/2$, $T=2/4/8$}} \\
    \quad Complex kernel & $\ge7.5/71.5/392$ & $51/181/687$ \\
    \quad SGD network, divided by $m_G$ & bounded below & $88/36/32$ \\
    \multicolumn{3}{l}{\emph{Information loss, $\rho=0.3$}} \\
    \quad Affine readouts of $N$, $T=2/4/8/32$ & $0.083/0.213/0.387/0.736$ & $0.083/0.215/0.386/0.734$ \\
    \quad Any function of a pooled beam power, same $T$ & $0.079/0.196/0.341/0.627$ & $0.080/0.197/0.340/0.623$ \\
    \quad Any function of $N$, $T\to\infty$, $r=2/3/6$ & $0.833/0.583/0.310$ & $0.823/0.595/0.302$ \\
    \multicolumn{3}{l}{\emph{Session rate}} \\
    \quad Least squares ($m=32$, $p=24$) and minimum norm ($m=64$, $p=100$), $s=0$ & $3.50$; $1.87$ & $3.46$; $1.77$ \\
    \quad Bayes bound $B_p(m)$, $p=24$, $s=2$, $m=8/16/32/64$ & $1.60/1.27/0.82/0.43$ & $1.59/1.27/0.82/0.44$ \\
    \multicolumn{3}{l}{\emph{Hardware phase}} \\
    \quad Wi-Fi capture fraction, power / one reference / outer product ($M=4$) & $0.20/0.45/1$ & $0.22/0.45/1.00$ \\
    \bottomrule
  \end{tabular}
  \end{adjustbox}
  \vskip -0.1in
\end{table}

\subsection{The measurement model on raw data}

We used raw measurements from four public datasets without the authors' preprocessing (Appendix~\ref{app:data}): HuPR, a 77\,GHz radar dataset
with camera-derived pose labels \citep{lee2023hupr} (10 sequences); mmRadPose, a 60\,GHz radar dataset with optical motion-capture labels for
twelve subjects \citep{engel2025advanced} (429 recordings); RT-Pose, a 79\,GHz cascaded radar with $M=192$ virtual channels \citep{ho2024rtpose}
(11 sequences covering standing and walking subjects, indoor and outdoor scenes, several persons and occlusion); and MMWiLoc, which records a
77\,GHz radar and a 2.4\,GHz Wi-Fi receiver in the same scenes \citep{ding2025mmwiloc} (13 recordings). The four datasets differ in carrier
frequency, frame interval, aperture and activity, which makes it possible to separate general properties of coherent measurements from
properties of a particular set-up.

Table~\ref{tab:physics} tests the temporal structure \eqref{eq:twoscale}. The radar hardware is phase-coherent between frames in all four
datasets, so that any decorrelation of the body echo is physical. Coherence was estimated with a bias-corrected estimator, because the
magnitude of a sample correlation is biased upwards when the true value is small (Appendix~\ref{app:data}). On the raw static component, the
coherence at the range cells of the body is flat from $0.1$\,s to $5$\,s in mmRadPose and MMWiLoc, at levels between $0.46$ and $0.68$. This
persistent component consists of echoes from static reflectors that share the range cells of the body and, for held postures, of the static
body itself. After the recording mean is removed, the remaining coherence decays to near zero within about half a second, except for the held
T-pose of mmRadPose, which retains a level of about $0.15$. On HuPR and for standing subjects in RT-Pose, the body cells show neither a persistent
level nor coherence between frames, which corresponds to $\rho\approx0$. Within one-second windows, the fourth-moment ratio of the de-meaned echo
is close to the Gaussian reference for quasi-static activity and higher during walking, when the intensity changes as the body crosses range
cells. The Wi-Fi recordings of the same scenes show the hardware symmetry of Section~\ref{sec:wifi}: the per-antenna phase is uniformly random
between packets (mean resultant length $0.014$ of the phase increments), the conjugate product between antennas is stable ($0.971$), and aligning
packets to the static path raises the inter-packet coherence from about $0.05$ to above $0.90$, after which the dynamic residual decorrelates like
the radar body echo.

\begin{table}[t]
  \caption{Temporal structure of the body echo on raw radar data. Coherence values are averages over recordings of the bias-corrected coherence at
the range cells of the body; the other columns are medians. The coupling-path phase is the standard deviation of the inter-frame phase change
of the direct transmitter-to-receiver path, a measure of hardware coherence. The fourth-moment ratio $\EE|z|^4/(\EE|z|^2)^2$ is computed in
one-second windows after removing the window mean, and the column ``Gaussian'' gives the reference $2(1-1/n)$ for circular Gaussian data
with $n$ frames per window. Lags are rounded to multiples of the frame interval ($0.13$\,s instead of $0.1$\,s for mmRadPose).}
  \label{tab:physics}
  \vskip 0.05in
  \footnotesize
  \centering
  \setlength{\tabcolsep}{3pt}
  \begin{adjustbox}{max width=\linewidth,center}
  \begin{tabular}{l|ccccccccc}
    \Xhline{1.2pt}
    \toprule
    & & Frame & Coupling-path & \multicolumn{2}{c}{Raw coherence} & \multicolumn{2}{c}{Mean removed} & \multicolumn{2}{c}{Fourth-moment ratio} \\
    \cmidrule(lr){5-6}\cmidrule(lr){7-8}\cmidrule(l){9-10}
    Dataset & Carrier & interval & phase & $0.1$\,s & $1$--$5$\,s & $0.1$\,s & $1$\,s & measured & Gaussian \\
    \midrule
    HuPR & 77\,GHz & 100\,ms & $<0.1^\circ$ & $0.10$ & $\le0.04$ & $0.10$ & $0.04$ & $1.74$ & $1.80$ \\
    mmRadPose, all & 60\,GHz & 67\,ms & $0.069^\circ$ & $0.72$ & $\mathbf{0.68}$ & $0.17$ & $0.06$ & $1.91$ & $1.87$ \\
    mmRadPose, held T-pose & 60\,GHz & 67\,ms & -- & $0.76$ & $\mathbf{0.59}$ & $0.53$ & $\mathbf{0.16}$ & -- & -- \\
    RT-Pose, standing & 79\,GHz & 100\,ms & $0.03^\circ$ & $0.05$ & $0.05$ & $0.02$ & $0.03$ & $1.85$ & $1.80$ \\
    MMWiLoc, walking & 77\,GHz & 50\,ms & $0.086^\circ$ & $0.48$ & $\mathbf{0.46}$ & $0.18$ & $0.01$ & \textcolor{worst}{$2.72$} & $1.90$ \\
    \bottomrule
  \end{tabular}
  \end{adjustbox}
  \par\vspace{2pt}{\scriptsize Bold: coherence that persists to lags of one second or more (a persistent component, $\rho>0$); red: a fourth-moment ratio clearly above
the Gaussian reference.\par}
  \vskip -0.1in
\end{table}

The large aperture of RT-Pose also gives direct access to the spatial structure of the body echo. Within one-second windows, the spatial
covariance of the body echo, after removal of the recording mean, has a participation ratio $(\trace S)^2/\trace(S^2)$, a smooth measure of the
effective rank, between $2.5$ and $5.8$ across the eleven sequences when all 192 channels are used, compared with $174$ for white noise with the
same number of snapshots (Table~\ref{tab:rank}). The effective rank grows slowly with the aperture and is larger for subjects at $2.2$--$2.5$\,m
($3.7$--$5.2$) than at $5.4$--$6.0$\,m ($2.6$--$3.2$), as expected when it is set by the angular extent of the body relative to the angular
resolution. \textbf{The body therefore occupies few spatial modes even on a large array}, which is the regime in which
Theorem~\ref{thm:tri}(ii)(c) predicts a substantial information loss for the pooled covariance.

\begin{table}[t]
  \caption{Participation ratio of the spatial covariance of the body echo on RT-Pose for centred sub-arrays of $M$ virtual channels ($M\le86$ from
the uniform linear array, $M=192$ for the full two-dimensional array), estimated from one-second windows of $1920$ snapshots.}
  \label{tab:rank}
  \vskip 0.05in
  \footnotesize
  \centering
  \setlength{\tabcolsep}{3pt}
  \begin{adjustbox}{max width=\linewidth,center}
  \begin{tabular}{l|cccccc}
    \Xhline{1.2pt}
    \toprule
    Number of channels $M$ & $8$ & $16$ & $32$ & $64$ & $86$ & $192$ \\
    \midrule
    \rowcolor{oursbg}
    \textbf{Body echo} (range over 11 sequences) & $1.2$--$1.9$ & $1.6$--$3.0$ & $1.6$--$3.0$ & $1.7$--$3.5$ & $2.1$--$4.6$ & $\mathbf{2.5}$--$\mathbf{5.8}$ \\
    White noise, same number of snapshots & $8.0$ & $15.9$ & $31.5$ & $61.9$ & $82.4$ & $174.5$ \\
    \bottomrule
  \end{tabular}
  \end{adjustbox}
  \par\vspace{2pt}{\scriptsize Shaded: body echo; the white-noise row is the reference for the same number of snapshots. Bold: the full 192-channel array.\par}
  \vskip -0.1in
\end{table}

\subsection{Learning with motion-capture labels}

The learning predictions were tested on mmRadPose, whose optical motion-capture labels are accurate in three dimensions and whose twelve
subjects permit a cross-subject evaluation, and HuPR served as a control without a persistent component. To isolate the effect of the representation, all experiments use one readout, principal component
analysis followed by ridge regression, with the penalty selected separately for each representation on held-out data from a single grid.
Features are computed from the static component of each frame in the beam domain, and errors on mmRadPose are mean per-joint position
errors of 26 joints relative to the pelvis. Absolute errors are therefore higher than those of deep models on this dataset \citep{mueller2025radproposer}, and only
relative comparisons between representations are interpreted.

The theory predicts two distinct mechanisms by which naive pooling can be less accurate than a representation that separates the looks, and
the protocol is designed to separate them. Within a recording, the subject and the environment are fixed, so that only the information loss of
Theorem~\ref{thm:tri} is relevant. Across subjects, the coherent look additionally carries session-specific nuisance, which
Theorem~\ref{thm:session} predicts to be learned at the rate of the number of training subjects. Both mechanisms act through the persistent
component, so that removing the recording mean from every frame, which removes every component that is constant over a recording, should
reduce both differences. We therefore evaluate every representation within recordings (blocked five-fold cross-validation) and across
subjects (leave-one-subject-out over the twelve subjects), each with and without the recording mean (Table~\ref{tab:labels}).

\begin{table}[t]
  \caption{Pose error on mmRadPose relative to the prior (the mean training pose, $18.8$\,cm) for windows of $W=8$ frames ($0.53$\,s). The last two
rows give error ratios with 95\% bootstrap confidence intervals over subjects; values below one favour the first representation. ``Mean
removed'' subtracts the recording mean of the complex beam signal from every frame.}
  \label{tab:labels}
  \vskip 0.05in
  \footnotesize
  \centering
  \setlength{\tabcolsep}{3pt}
  \begin{adjustbox}{max width=\linewidth,center}
  \begin{tabular}{l|cccc}
    \Xhline{1.2pt}
    \toprule
    & \multicolumn{2}{c}{Within recordings} & \multicolumn{2}{c}{Across subjects} \\
    \cmidrule(lr){2-3}\cmidrule(l){4-5}
    Representation & Raw & Mean removed & Raw & Mean removed \\
    \midrule
    \multicolumn{5}{l}{\emph{Pooled over the window}} \\
    \quad Naive pooling & $0.817$ & $0.800$ & $0.948$ & $0.845$ \\
    \quad Pool-then-power (coherent look) & \textcolor{worst}{$0.854$} & \textcolor{worst}{$0.874$} & \textcolor{worst}{$0.983$} & \textcolor{worst}{$0.897$} \\
    \rowcolor{oursbg}
    \multicolumn{5}{l}{\emph{Separated looks}} \\
    \rowcolor{oursbg}
    \quad \textbf{Incoherent looks} & $0.792$ & $\mathbf{0.792}$ & $\mathbf{0.821}$ & $\mathbf{0.821}$ \\
    \rowcolor{oursbg}
    \quad \textbf{Look-aware} & $\mathbf{0.773}$ & $0.808$ & $0.877$ & $0.842$ \\
    \midrule
    \multicolumn{5}{l}{\emph{Error ratios}} \\
    \quad Look-aware / naive & $\mathbf{0.945}$ {\scriptsize[.938,.954]} & \textcolor{worst}{$1.011$} {\scriptsize[1.006,1.015]} & $\mathbf{0.925}$ {\scriptsize[.908,.944]} & $0.996$ {\scriptsize[.989,1.003]} \\
    \quad Incoherent / naive & $\mathbf{0.969}$ {\scriptsize[.959,.979]} & $\mathbf{0.990}$ {\scriptsize[.985,.995]} & $\mathbf{0.866}$ {\scriptsize[.847,.885]} & $\mathbf{0.971}$ {\scriptsize[.965,.978]} \\
    \bottomrule
  \end{tabular}
  \end{adjustbox}
  \par\vspace{2pt}{\scriptsize Shaded: representations that separate the looks; bold: best representation in each column, or a ratio whose interval lies below one;
red: weakest representation in each column, or a ratio whose interval lies above one.\par}
  \vskip -0.1in
\end{table}

\paragraph{Within recordings.} Naive pooling is less accurate than the look-aware statistic, with an error ratio of $0.945$ whose confidence
interval excludes one, and pool-then-power, which retains only the coherent look, is the least accurate representation, as
Proposition~\ref{prop:order}(a) predicts. Removing the recording mean eliminates the difference between naive pooling and the look-aware
statistic ($1.011$), consistent with the role of the persistent component in Proposition~\ref{prop:order}(b) and Theorem~\ref{thm:tri}(ii). For
the held T-pose, whose fluctuating component retains a persistent level after the mean is removed (Table~\ref{tab:physics}), the look-aware
statistic remains more accurate than naive pooling ($0.908$, interval $[0.892,0.924]$). The incoherent looks give identical errors with and
without the recording mean, as Proposition~\ref{prop:envinv} requires.

\paragraph{Across subjects.} The deficit of naive pooling relative to the incoherent looks is larger than within recordings ($0.866$ at eight
frames, $0.835$ at 32 frames, and $0.805$ for the T-pose at 32 frames), and the look-aware statistic is less accurate than the incoherent looks
that it contains ($1.068$), which is the reversal between protocols predicted by Corollary~\ref{cor:keepcoh}. Removing the recording mean
reduces the cross-subject deficit of naive pooling to $0.971$, which indicates that the deficit is dominated by persistent nuisance rather than
by the within-session information loss. The session model of Theorem~\ref{thm:session} also describes these features: in the
principal-component space of the readout, $81\%$ of the variance of the coherent-look features is constant within a subject, compared with $4\%$
for the incoherent looks, and the between-subject covariance of the coherent features has an effective dimension (participation ratio) of
about five. Sessions thus correspond to subjects, and the number of training subjects is comparable to the nuisance dimension, which is
the regime in which Corollary~\ref{cor:keepcoh} predicts a cost of the coherent look unless its transferable signal is large. Table~\ref{tab:mscaling} tests the session rate by varying the number $m$ of training subjects. The representations that retain the coherent look improve markedly with $m$, and the excess error of the look-aware
statistic over the incoherent looks decreases from $0.18$ to $0.06$ as $m$ grows from one to ten, whereas the incoherent looks and the
within-frame dynamic features, which are invariant to coherent nuisance by the argument of Proposition~\ref{prop:envinv} applied within the
frame, improve less. 

\begin{table}[t]
  \caption{Cross-subject pose error on mmRadPose relative to the prior as a function of the number $m$ of training subjects ($W=8$,
leave-one-subject-out; for $m<10$, averages over three random subsets of the ten available training subjects per fold, with standard errors
below $0.03$).}
  \label{tab:mscaling}
  \vskip 0.05in
  \footnotesize
  \centering
  \setlength{\tabcolsep}{3pt}
  \begin{adjustbox}{max width=\linewidth,center}
  \begin{tabular}{l|ccccc}
    \Xhline{1.2pt}
    \toprule
    Representation & $m=1$ & $m=2$ & $m=4$ & $m=7$ & $m=10$ \\
    \midrule
    \multicolumn{6}{l}{\emph{Contain the coherent look}} \\
    \quad Naive pooling & \textcolor{worst}{$1.127$} & \textcolor{worst}{$1.052$} & \textcolor{worst}{$0.986$} & \textcolor{worst}{$0.964$} & \textcolor{worst}{$0.949$} \\
    \quad Look-aware & $1.091$ & $1.000$ & $0.919$ & $0.894$ & $0.878$ \\
    \rowcolor{oursbg}
    \multicolumn{6}{l}{\emph{Invariant to coherent nuisance}} \\
    \rowcolor{oursbg}
    \quad \textbf{Incoherent looks only} & $0.910$ & $0.870$ & $0.839$ & $0.828$ & $0.822$ \\
    \rowcolor{oursbg}
    \quad \textbf{Within-frame de-meaned dynamic features} & $\mathbf{0.849}$ & $\mathbf{0.793}$ & $\mathbf{0.758}$ & $\mathbf{0.744}$ & $\mathbf{0.738}$ \\
    \bottomrule
  \end{tabular}
  \end{adjustbox}
  \par\vspace{2pt}{\scriptsize Shaded: representations invariant to coherent nuisance; bold: best in each column; red: weakest in each column.\par}
  \vskip -0.1in
\end{table}

\paragraph{The statistics of the theory and nonlinear readouts.} The comparisons above use log beam powers and a linear readout, which leaves
two questions: whether the conclusions hold for the matrix statistics in which the theory is formulated, and whether a nonlinear predictor can
recover what naive pooling discards. Table~\ref{tab:readouts} answers both within recordings, where only the information loss is relevant. With
linear readouts of the matrices themselves, over the twelve virtual channels and without dimension reduction, the look-aware pair
$(\xbar\xbar^H,\Sperp)$ is more accurate than the pooled matrix $N$, and the difference nearly vanishes when the recording mean is removed, as in
Table~\ref{tab:labels}. The pooled matrix is in turn more accurate than its diagonal, the pooled channel powers, which agrees with the small share
of a second-order target that elementwise powers capture (Proposition~\ref{prop:hw}(b)). With a two-hidden-layer network as the readout of the
log beam powers, the errors of all representations drop substantially, to $7.3$\,cm for the look-aware statistic, but the deficit of naive
pooling becomes larger rather than smaller ($0.798$, and $0.705$ for the T-pose), and it again disappears when the persistent component is
removed. \textbf{A nonlinear predictor does not recover the information that pooling removes}, as Theorem~\ref{thm:tri}(ii)(b) states for every
function of the pooled beam powers. Across subjects, the linear readouts of the matrices reproduce the reversal of Table~\ref{tab:labels}: the
incoherent looks are more accurate than $N$ ($0.913$) and than the look-aware pair ($1.049$ for the pair relative to the incoherent looks).

\begin{table}[t]
  \caption{Within-recording error ratios on mmRadPose ($W=8$) for linear readouts of the matrix statistics of Proposition~\ref{prop:looks}
(entries of $N$, $\xbar\xbar^H$ and $\Sperp$ over twelve virtual channels and eleven range cells, ridge regression without dimension reduction)
and for a two-hidden-layer network on the log beam powers of Table~\ref{tab:labels}; 95\% bootstrap intervals over subjects.}
  \label{tab:readouts}
  \vskip 0.05in
  \footnotesize
  \centering
  \setlength{\tabcolsep}{3pt}
  \begin{adjustbox}{max width=\linewidth,center}
  \begin{tabular}{l|cc}
    \Xhline{1.2pt}
    \toprule
    Readout and ratio & Raw & Mean removed \\
    \midrule
    \multicolumn{3}{l}{\emph{Linear readout of the matrix entries}} \\
    \quad Look-aware pair / $N$ & $\mathbf{0.966}$ {\scriptsize[.960,.972]} & $\mathbf{0.992}$ {\scriptsize[.990,.993]} \\
    \quad $N$ / diagonal of $N$ & $\mathbf{0.859}$ {\scriptsize[.846,.874]} & $\mathbf{0.908}$ {\scriptsize[.898,.919]} \\
    \multicolumn{3}{l}{\emph{Network readout of the log beam powers}} \\
    \quad Look-aware / naive & $\mathbf{0.798}$ {\scriptsize[.784,.815]} & \textcolor{worst}{$1.040$} {\scriptsize[1.029,1.053]} \\
    \quad Look-aware / naive, T-pose & $\mathbf{0.705}$ {\scriptsize[.675,.735]} & $0.975$ {\scriptsize[.926,1.022]} \\
    \bottomrule
  \end{tabular}
  \end{adjustbox}
  \par\vspace{2pt}{\scriptsize Values below one favour the first representation. Bold: interval below one; red: interval above one.\par}
  \vskip -0.1in
\end{table}

\paragraph{A control without a persistent component.} The two mechanisms above both require a persistent component, and the theory
therefore predicts no gap where there is none. HuPR provides this control: its body cells show neither a persistent level nor coherence
between frames (Table~\ref{tab:physics}). Under the same within-recording protocol, applied to its ten sequences with camera-derived labels,
the look-aware statistic and naive pooling are equally accurate (error ratio $1.003$, interval $[0.984,1.025]$; $1.013$ after removing the
recording mean), although both representations are informative ($0.59$ of the prior error). Removing the coherent look increases the error
within recordings (incoherent looks against naive pooling, $1.18$), consistent with the benefit of the coherent look within a session
(Section~\ref{sec:nuisance}). The difference between naive pooling and the look-aware statistic thus appears on the dataset with a persistent
component and not on the dataset without one, as Theorem~\ref{thm:tri} predicts.

% ==================================================================
\section{Discussion and limitations}
\label{sec:discussion}

The results of this paper relate three practical design questions in RF learning, namely how to aggregate frames, how much the architecture
should know about phase, and which components transfer across subjects, to the symmetry group of a window and to the deviation of a learner's
invariance from it. The analysis has several limitations that bound the interpretation of these results. The model assumes a scene that is
constant within a window and Gaussian speckle; the raw data support this within quasi-static windows but show non-stationary intensities during
walking and Doppler spread within long frames, which can be handled by including the Doppler dimension in the array manifold but are not
analysed separately. The invariance of Proposition~\ref{prop:envinv} concerns additive persistent terms; differences of the body echo between
subjects and multipath that moves with the body are not removed by any of the representations studied. The information losses of Theorem~\ref{thm:tri} are local statements at a diffuse scene, and part (c) is established at
the level of local asymptotic normality. The lower bounds on sample complexity are proved for diffuse scenes; for structured scenes we give
only a weaker bound (Appendix~\ref{app:hierarchy}), although the low effective ranks measured on RT-Pose suggest that a bound in terms of the
effective rank of the scene is the relevant one. Theorem~\ref{thm:fl} requires noisy labels and does not cover coordinate-wise adaptive
optimizers, although the experiments show a similar scaling for Adam. The label experiments use one dataset with motion-capture labels and one control dataset with camera-derived
labels, and mostly linear readouts chosen to compare representations under identical conditions, so that their conclusions concern the relative merit of
representations rather than state-of-the-art accuracy. Finally, the Wi-Fi capture fractions of Proposition~\ref{prop:hw} have been confirmed only
in simulation, because the available Wi-Fi data have two receive antennas and no pose labels.

The analysis also raises questions beyond its scope. A sample-complexity bound in terms of the effective rank of the scene, an extension of the
equivariant lower bound to adaptive optimizers, and a joint treatment of the session and environment shifts of Section~\ref{sec:nuisance}
appear within reach of the techniques used here. A complementary question is what invariance cannot provide: Appendix~\ref{app:diffraction}
shows that distinguishing scatterer configurations inside one beam requires a number of frames that grows faster than exponentially in their
complexity, which limits the static spatial detail that any learner can recover from few channels.

\section{Conclusion}
\label{sec:conclusion}

Coherent wireless measurements are generated by a physical process with three structural properties: a per-frame phase symmetry, a
decomposition of frames into coherent and incoherent looks, and a separation of the persistent nuisance of environments and subjects from the
fluctuating body echo. Together they define an exact symmetry group of a window of frames. We showed that learners with less invariance than this
group pay in samples, that learners with more invariance, including the common multi-frame heatmap, lose information that no downstream
predictor can recover, and that persistent nuisance makes the coherent look transferable only at the rate of the number of training subjects.
These predictions are reflected in raw measurements from four datasets and in experiments with motion-capture labels that separate the
within-session and cross-session mechanisms. The results suggest that, for RF sensing, a learner's symmetries and its order of temporal
aggregation are best derived from the measurement process rather than inherited from vision.

% \section*{Acknowledgments}
% Add acknowledgments here if needed.

\bibliographystyle{plainnat}
\bibliography{example_paper}

\appendix

% ==================================================================
\section{Proofs for Sections~\ref{sec:model} and~\ref{sec:looks}}
\label{app:looks}

Throughout the appendix we use two facts about circular complex Gaussian vectors. If $y\sim\CN(0,\Gamma)$, then for Hermitian $A,B$,
$\EE[y^HAy]=\trace(A\Gamma)$ and $\Cov(y^HAy,y^HBy)=\trace(A\Gamma B\Gamma)$, which follows from Isserlis' theorem. If $y_1,y_2$ are jointly circular
Gaussian scalars, then $\Cov(|y_1|^2,|y_2|^2)=|\Cov(y_1,y_2)|^2$.

\begin{proof}[Proof of Lemma~\ref{lem:gauss}]
$X$ is a linear function of the jointly circular Gaussian vector $(h,g_1,\dots,g_T,\varepsilon_1,\dots,\varepsilon_T)$ and is therefore circular
Gaussian with mean zero. Since $\EE[c_tc_s^H]=\rho I_K+(1-\rho)\delta_{ts}I_K$, we obtain
$\Cov(x_t,x_s)=(\rho+(1-\rho)\delta_{ts})S_\theta+\delta_{ts}\sigma^2I_M$, which is the $(t,s)$ block of $J_\rho\otimes S_\theta+\sigma^2I_{TM}$.
Circularity gives invariance under a common phase. For a general coherence matrix, $\EE[c_tc_s^H]=K_{ts}I_K$ gives the block $K_{ts}S_\theta+\delta_{ts}\sigma^2I_M$
in the same way.
\end{proof}

\begin{proof}[Proof of Proposition~\ref{prop:looks}]
Let $U$ be the unitary matrix with columns $u_j$. The vector $(y_0;\dots;y_{T-1})=(U^H\otimes I_M)\operatorname{vec}(X)$ is circular Gaussian with
covariance $U^HKU\otimes S_\theta+\sigma^2I=\operatorname{diag}(\kappa_j)\otimes S_\theta+\sigma^2I$, which gives independence and the marginal laws.
A frame mixing $V$ maps the covariance to $VKV^H\otimes S_\theta+\sigma^2I$, so it preserves the law for every $S_\theta$ if and only if $VKV^H=K$,
that is, $VK=KV$. In the coordinates of the looks, such a $V$ acts as a block-diagonal unitary matrix $B=U^HVU$ with one block $B_\kappa\in U(m_\kappa)$
for each eigenspace of multiplicity $m_\kappa$, and it maps $Y_\kappa=(y_j)_{j:\kappa_j=\kappa}\in\CC^{M\times m_\kappa}$ to $Y_\kappa B_\kappa^\top$. The
matrix $\Sigma_\kappa=Y_\kappa Y_\kappa^H$ is unchanged. Conversely, if $Y_\kappa Y_\kappa^H=Y'_\kappa Y_\kappa'^H$, the polar decomposition gives a unitary $Q$
with $Y'_\kappa=Y_\kappa Q$, so that $(\Sigma_\kappa)_\kappa$ is a maximal invariant. The joint density of the looks is proportional to
$\prod_\kappa\det(\kappa S_\theta+\sigma^2I)^{-m_\kappa}\exp\{-\trace((\kappa S_\theta+\sigma^2I)^{-1}\Sigma_\kappa)\}$ and depends on the data only through
$(\Sigma_\kappa)_\kappa$, so that the Fisher--Neyman factorization theorem gives sufficiency. For $K=J_\rho$, the vector $\one/\sqrt T$ is an
eigenvector with eigenvalue $1-\rho+\rho T$ and its orthogonal complement is an eigenspace with eigenvalue $1-\rho$; the commutant of $J_\rho$
consists of the unitary matrices that preserve both subspaces, which is $U(1)\times U(T-1)$; and the two matrices $\Sigma_\kappa$ are
$y_0y_0^H=T\xbar\xbar^H$ and $\sum_tx_tx_t^H-T\xbar\xbar^H=\Sperp$. For $\rho=0$, $K=I$ has a single eigenspace, $G_K=U(T)$, and
$\Sigma_1=\sum_tx_tx_t^H$.
\end{proof}

\begin{proof}[Proof of Proposition~\ref{prop:order}]
(a) With $K=I$, $\operatorname{vec}(WX^\top)\sim\CN(0,(WW^H)\otimes\Gamma_\theta)$ with $\Gamma_\theta=S_\theta+\sigma^2I$. Writing $WW^H=V\Lambda V^H$ with
$r'$ nonzero eigenvalues, the $r'$ rows of $\Lambda_+^{-1/2}V_+^HWX^\top$ are independent $\CN(0,\Gamma_\theta)$ vectors, $WX^\top$ is a deterministic
function of them, and conversely. Hence $WX^\top$ and $r'$ independent frames define the same statistical experiment, and $\psi$ can only garble
it, which holds for every prior and every loss. (b) The scalars $z_t=w^Hx_t$ are jointly circular Gaussian with $\Cov(z_t,z_s)=aK_{ts}+b\delta_{ts}$,
so that $\EE I_T=a+b$ and, by the covariance identity for squared moduli, $\Var(I_T)=T^{-2}\sum_{t,s}|aK_{ts}+b\delta_{ts}|^2=\|aK+bI\|_F^2/T^2$.
For $K=J_\rho$, $\|aJ_\rho+bI\|_F^2=T(a+b)^2+T(T-1)\rho^2a^2$, which gives the stated expression. For stationary $K$,
$\|aK+bI\|_F^2/T^2=a^2\|K\|_F^2/T^2+O(1/T)$ and $\|K\|_F^2/T^2=T^{-1}\sum_{|l|<T}(1-|l|/T)|k(l)|^2$, which by Wiener's theorem converges to the sum of
the squared masses of the atoms of the spectral measure of $k$; hence $N_{\mathrm{eff}}\to\infty$ if and only if there are no atoms. Under
\eqref{eq:twoscale}, $aK+bI=a\rho\one\one^\top+(a(1-\rho)R+bI)$ is a sum of two positive semidefinite matrices, and since $\trace(AB)\ge0$ for
positive semidefinite $A,B$, $\|aK+bI\|_F^2\ge a^2\rho^2T^2$, which gives the bound. Conditionally on $h$, the strong law of large numbers applied to
$g_t$ and $\varepsilon_t$ gives the almost sure limits.
\end{proof}

% ==================================================================
\section{Proofs and complements for Section~\ref{sec:hierarchy}}
\label{app:hierarchy}

\subsection{The orbit-dimension bound}

\begin{proof}[Proof of Lemma~\ref{lem:orbit}]
For $g\in G$ let $f^\star_g=f^\star\circ g^{-1}$. If a sample $S$ is drawn with target $f^\star$, then $gS=((gX_i,y_i))_i$ is distributed as a
sample with target $f^\star_g$, because $\mu$ is invariant. Equivariance gives $\hat f_{gS}=\hat f_S\circ g^{-1}$, so
$\|\hat f_{gS}-f^\star_g\|=\|\hat f_S-f^\star\|$, and the expected risk is the same for every target in the orbit. We may therefore average over a
Haar-distributed $g$, in which case the inputs are independent of $g$. Conditionally on the inputs, the predictor lies in a fixed space $W$
spanned by the constant function and $n$ data-dependent functions. Since $V$ is invariant, the orthogonal projection $P_V$ commutes with the group
action, and constants lie in the trivial isotypic component, so $U=P_VW$ has dimension at most $n$ and
$\|\hat f-f^\star_g\|^2\ge\|P_Vf^\star\|^2-\|\Pi_UP_Vf^\star_g\|^2$. The operator $\Sigma=\EE_g(P_Vf^\star_g)(P_Vf^\star_g)^\top$ commutes with
the action; by Schur's lemma its blocks between non-isomorphic components vanish, and on each $H_i$ it is a symmetric element of the
commutant, hence a scalar for real, complex and quaternionic types alike. Taking traces gives $\Sigma|_{H_i}=(\|P_{H_i}f^\star\|^2/D_i)I$ and
$\EE_g\|\Pi_UP_Vf^\star_g\|^2=\trace(\Pi_U\Sigma)\le n\|\Sigma\|_{\mathrm{op}}$.
\end{proof}

\begin{proof}[Proof of Theorem~\ref{thm:hier}]
All three groups preserve the isotropic scale mixture $\mu$. In real coordinates $\xi=(\operatorname{Re}X,\operatorname{Im}X)\in\RR^{2TM}$ the
target is $f_Q(\xi)=\xi^\top B\xi$ with
$B=\frac1TI_T\otimes\big[\begin{smallmatrix}\operatorname{Re}Q&-\operatorname{Im}Q\\\operatorname{Im}Q&\operatorname{Re}Q\end{smallmatrix}\big]$, which is traceless.
Under $O(2TM)$, $U(TM)$ and the channel-unitary group, the target lies, respectively, in the space of quadratic forms with traceless symmetric
$2TM\times2TM$ matrix, with traceless Hermitian $TM\times TM$ matrix, and of the form $\frac1T\sum_tx_t^HAx_t$ with traceless Hermitian $M\times M$
matrix. These are the traceless symmetric representation of $O(d)$ and the adjoint representations of $U(TM)$ and $U(M)$, which are
irreducible with dimensions $d(d+1)/2-1$, $(TM)^2-1$ and $M^2-1$; the maps from matrices to quadratic forms are injective because $\mu$ has a
density. Lemma~\ref{lem:orbit} with a single component gives the lower bounds. For the upper bounds, each kernel has a finite-dimensional
reproducing kernel Hilbert space that contains $f_Q$: all polynomials of degree at most two in $\xi$, of dimension $\binom{2TM+2}{2}$; the span of
constants and Hermitian forms, of dimension $(TM)^2+1$; and the span of constants and $\langle A,\frac1T\sum_tx_tx_t^H\rangle$, of dimension
$M^2+1$. For $n$ at least this dimension, the evaluation functionals at $n$ independent points from a density span the dual space almost surely,
because the determinant of a square design is a nonzero polynomial in the sample, and the minimum-norm interpolant equals $f_Q$.
\end{proof}

\subsection{Equivariant algorithms}

\begin{lemma}[Packing of the Grassmannian; \citealt{szarek1982nets,pajor1998metric}]\label{lem:grass}
There is an absolute constant $c_0>0$ such that for all $1\le k\le n/2$ there exist $N\ge e^{k(n-k)}$ subspaces of $\RR^n$ of dimension $k$ whose
orthogonal projectors satisfy $\|P_{U_i}-P_{U_j}\|_F\ge c_0\sqrt k$ for $i\neq j$.
\end{lemma}

\begin{proof}[Proof of Theorem~\ref{thm:fl}]
\emph{Orbit.} Each group preserves $\mu$, and $f_Q\circ g^{-1}$ ranges over the targets obtained by replacing the $+1$ eigenspace of the
corresponding real or complex operator by any subspace of the same dimension. As in Lemma~\ref{lem:orbit}, the expected risk $R$ is the same for
every such target. \emph{Packing.} For real coordinates of $\CN(0,I)$, $\Var(\xi^\top A\xi)=\frac12\|A\|_F^2$ for symmetric $A$, so that
$\|f_Q\|^2=M/T$. For $O(2TM)$, $f_U(\xi)=\frac1T\xi^\top(2P_U-I)\xi$ with $U$ of dimension $TM$ in $\RR^{2TM}$; Lemma~\ref{lem:grass} with
$k=TM$, $n=2TM$ gives $N\ge e^{T^2M^2}$ targets with $\|f_{U_i}-f_{U_j}\|^2=\frac2{T^2}\|P_{U_i}-P_{U_j}\|_F^2\ge2c_0^2\|f_Q\|^2$. For $U(TM)$ we use
complexifications of real subspaces of dimension $TM/2$ in $\RR^{TM}$, whose real projectors are $\operatorname{diag}(P_U,P_U)$; this gives
$N\ge e^{T^2M^2/4}$ and the same relative separation. The channel-unitary case is identical with $k=M/2$. \emph{Information.} With $J$ uniform on
the packing and inputs independent of $J$, the chain rule and the Gaussian-channel bound give
$I(J;S)\le\sum_i\EE_X\frac12\log(1+\EE[f_J(X)^2\mid X]/\sigma_y^2)\le\frac n2\log(1+\snr_y)$. \emph{Fano.} If
$\|\mathcal A(S)-f_J\|^2<\frac{c_0^2}{2}\|f_Q\|^2$, the nearest packing element identifies $J$. Fano's inequality gives
$\Pr(\hat J\neq J)\ge1-(I(J;S)+\log2)/\log N\ge\frac12$ under the stated condition on $n$, hence $R\ge\frac{c_0^2}{4}\|f_Q\|^2$.
\end{proof}

The covered algorithms are those whose updates commute with orthogonal transformations of the input. For a first layer $W$ with a
right-invariant initial law, $W_0\stackrel{d}{=}W_0g^\top$, and the gradient with respect to $W$ of a loss depending on $Wg\xi$ equals the gradient
with respect to $Wg$ multiplied by $g^\top$; momentum, weight decay, learning-rate schedules and early stopping on held-out data preserve this
relation, whereas coordinate-wise rescaling (Adam, AdaGrad) and per-coordinate input normalization do not.

\subsection{Partial coherence}

\begin{proof}[Proof of Lemma~\ref{lem:localbayes}]
By Proposition~\ref{prop:looks} the looks are independent with covariances $\Gamma_\parallel=(1-\rho+\rho T)S+\sigma^2I$ and
$\Gamma_\perp=(1-\rho)S+\sigma^2I$. Expanding the inverses at $S=I$ gives
$\Gamma_\parallel(S_\pm)^{-1}=\lambda_\parallel^{-1}I\mp\epsilon(1-\rho+\rho T)\Delta/\lambda_\parallel^2+O(\epsilon^2)$ and the analogous expression for
$\Gamma_\perp$; the log-determinant terms cancel to first order because $\trace\Delta=0$. Hence the log-density is
$\mathrm{const}+\epsilon f_\Delta(X)+O(\epsilon^2)$ along $S=I+\epsilon\Delta$, so that $f_\Delta$ is the score, and $\EE f_\Delta=0$ because
$\EE\,y^H\Delta y=\lambda\trace\Delta=0$ for $y\sim\CN(0,\lambda I)$. For such $y$, $\Var(y^H\Delta y)=\lambda^2\|\Delta\|_F^2$, which gives the
variances $a^2v_\parallel\|\Delta\|_F^2$ and $b^2v_\perp\|\Delta\|_F^2$; their ratio is $1:(T-1)$ when $\sigma\to0$.
\end{proof}

\begin{lemma}\label{lem:infoloss}
Let $s=\partial_\epsilon\log p_\epsilon(X)|_{\epsilon=0}$ be the score of a regular parametric family with finite Fisher information $I_X=\EE s^2$,
and let $Z=\zeta(X)$ be a statistic. Then $\min_\psi\EE(\psi(Z)-s)^2=I_X-I_Z$, where $I_Z$ is the Fisher information of the law of $Z$; in
particular, $\ell_Z(\Delta)=1-I_Z(\Delta)/I_X(\Delta)$.
\end{lemma}

\begin{proof}
The minimum is attained by $\psi(Z)=\EE[s\mid Z]$, and by the law of total variance it equals $\Var(s)-\Var(\EE[s\mid Z])$. Differentiating the
marginal density of $Z$ under the integral sign shows that $\EE[s\mid Z]$ is the score of the law of $Z$, whose variance is $I_Z$.
\end{proof}

\begin{proof}[Proof of Theorem~\ref{thm:tri}]
(i) The look-aware class contains $f_\Delta$ with coefficients $a\Delta$ and $b\Delta$; the interpolation argument of Theorem~\ref{thm:hier}
applies to its $2M^2+1$ linearly independent basis functions.

(ii)(a) Affine readouts of $N$ are the functions $g_{Q'}=y_0^HQ'y_0+\sum_jy_j^HQ'y_j$ and constants. Writing $Q'=c\Delta+Q''+\tau I$ with
$\trace(\Delta Q'')=\trace Q''=0$, the covariance identity shows that $g_{Q''}$ and the trace part are uncorrelated with $f_\Delta$ and only add
variance, so that the best approximation is $c(g_\parallel+g_\perp)$ with $g_\parallel=y_0^H\Delta y_0$ and $g_\perp=\sum_jy_j^H\Delta y_j$, which are
uncorrelated with variances $v_\parallel\|\Delta\|_F^2$ and $v_\perp\|\Delta\|_F^2$. Minimizing $\|ag_\parallel+bg_\perp-c(g_\parallel+g_\perp)\|^2$ over $c$ gives
$\enaive$. In the noiseless limit $a=1/\lambda_\parallel$ and $b=1/\lambda_\perp$, and substitution gives
$\enaive=\rho^2T(T-1)/\big((1-\rho+\rho T)^2+(T-1)(1-\rho)^2\big)$; the denominator equals $T(1+(T-1)\rho^2)$, which yields the stated form, and
comparison with Proposition~\ref{prop:order}(b) at $b=0$ identifies it with $1-N_{\mathrm{eff}}/T$. The value $1/2$ is attained when
$(T-1)\rho^2=1$.

(ii)(b) The law at $S=I$ is invariant under unitary changes of the channel basis, so we may take $w_k=e_k$ and replace $\Delta$ by
$(w_k^H\Delta w_l)_{kl}$. Write $y_{jk}$ for the $k$-th coordinate of $y_j$. Then
$f_\Delta=\sum_k\Delta_{kk}\phi_k+\sum_{k\ne l}\Delta_{kl}\chi_{kl}$ with $\phi_k=a|y_{0k}|^2+b\sum_{j\ge1}|y_{jk}|^2$ and
$\chi_{kl}=a\bar y_{0k}y_{0l}+b\sum_{j\ge1}\bar y_{jk}y_{jl}$, and $p_k=T^{-1}(|y_{0k}|^2+\sum_{j\ge1}|y_{jk}|^2)$. At $S=I$ the families
$(y_{jk})_j$, $k=1,\dots,M$, are independent. The transformation $y_{jk}\mapsto e^{\mathrm i\alpha_k}y_{jk}$ preserves the law and $p$, leaves each
$\phi_k$ unchanged and multiplies $\chi_{kl}$ by $e^{\mathrm i(\alpha_l-\alpha_k)}$; averaging over the $\alpha_k$ shows that the off-diagonal part is
uncorrelated with every function of $p$ and with the diagonal part, and that its variance is $v\sum_{k\ne l}|\Delta_{kl}|^2$ with
$v=a^2\lambda_\parallel^2+(T-1)b^2\lambda_\perp^2=\Var\phi_k$. By independence across beams, $\EE[\phi_k\mid p]=\EE[\phi_k\mid p_k]$. With
$|y_{0k}|^2=\lambda_\parallel E$ and $\sum_{j\ge1}|y_{jk}|^2=\lambda_\perp G$ for independent $E\sim\mathrm{Exp}(1)$ and $G\sim\mathrm{Gamma}(T-1,1)$, we
have $\phi_k=bTp_k+(a-b)\lambda_\parallel E$, and the residual of the diagonal part is $v\,e_{\mathrm{pow}}\sum_k\Delta_{kk}^2$ with
\begin{equation}\label{eq:epow}
e_{\mathrm{pow}}(\rho,T)=\frac{(a-b)^2\lambda_\parallel^2\;\EE\Var\big(E\mid\lambda_\parallel E+\lambda_\perp G\big)}{a^2\lambda_\parallel^2+(T-1)b^2\lambda_\perp^2}.
\end{equation}
Dividing by $\EE f_\Delta^2=v\|\Delta\|_F^2$ gives $\ell_p=1-\delta+\delta e_{\mathrm{pow}}$. The best affine predictor of $E$ from
$\lambda_\parallel E+\lambda_\perp G$ attains the value $\enaive$ in \eqref{eq:epow}, so that $e_{\mathrm{pow}}\le\enaive$.

For the limit, write $(\lambda_\parallel E+\lambda_\perp G)/\lambda_\parallel=E+B$ with $B=(\lambda_\perp/\lambda_\parallel)G$. The location Fisher
information of $\mathrm{Gamma}(k,1)$ is $1/(k-2)$ for $k>2$, so that $B$ has location information $J_B=(\lambda_\parallel/\lambda_\perp)^2/(T-3)$. For
$\eta\in(0,1)$, let $\psi_\eta$ be smooth and nondecreasing with $\psi_\eta(0)=0$ and $\psi_\eta=1$ on $[\eta,\infty)$. The density
$f_\eta(x)=e^{-x}\psi_\eta(x)/c_\eta$ with $c_\eta=\int_0^\infty e^{-x}\psi_\eta\ge e^{-\eta}$ is smooth, vanishes at the boundary and has finite Fisher
information $J_\eta$, and the law of $E$ is the mixture $c_\eta f_\eta+(1-c_\eta)f'_\eta$ with a probability density $f'_\eta$. By the law of total
variance applied to the mixture label and by the van Trees inequality applied to the component $f_\eta$,
$\EE\Var(E\mid E+B)\ge c_\eta/(J_\eta+J_B)$. As $T\to\infty$ with $\rho$ fixed, $\lambda_\parallel\sim\rho T$, so that $J_B\to\infty$ and
$\EE\Var(E\mid E+B)\ge c_\eta(\lambda_\perp/\lambda_\parallel)^2(T-3)(1+o(1))$. Since $a\to0$ while $b$ is fixed, the numerator of \eqref{eq:epow} is at least
$c_\eta b^2\lambda_\perp^2(T-3)(1+o(1))$ and the denominator is $(T-1)b^2\lambda_\perp^2(1+o(1))$. Hence $\liminf_Te_{\mathrm{pow}}\ge c_\eta\ge e^{-\eta}$ for
every $\eta>0$, and $e_{\mathrm{pow}}\to1$.

(ii)(c) We give the argument at the level of local asymptotic normality (LAN); the omitted steps are standard
\citep[Chapters~7 and~25]{vandervaart1998asymptotic}. Work in coordinates of $U$, so that $M=r$ and $S=I_r$, and consider the local alternatives
$S_h=I+h\Delta/\sqrt T$. Then $TN=y_0y_0^H+W$, where $W=\sum_{j\ge1}y_jy_j^H$ is a complex Wishart matrix with $T-1$ degrees of freedom and scale
$(1-\rho)S_h$, independent of $y_0=\sqrt{\kappa_\parallel}\,S_h^{1/2}\xi$ with $\xi\sim\CN(0,I_r)$ and $\kappa_\parallel=1-\rho+\rho T$. By the central limit
theorem for Wishart matrices, $Z_T=(W-(T-1)(1-\rho)I)/((1-\rho)\sqrt{T-1})=h\Delta+\mathcal G+o_P(1)$, where $\mathcal G$ is a standard Gaussian
element of the Hermitian matrices with the Frobenius inner product; the experiment of $W$ is therefore LAN with information $\|\Delta\|_F^2$ per
unit $h^2$, which equals the information of the whole window up to a factor $1+O(1/T)$. The pooled matrix gives
\[
\frac{TN-(T-1)(1-\rho)I}{(1-\rho)\sqrt{T-1}}=Z_T+\gamma_T\,vv^H,\qquad v=S_h^{1/2}\xi,\qquad\gamma_T=\frac{\kappa_\parallel}{(1-\rho)\sqrt{T-1}}\asymp\sqrt T .
\]
Because $\gamma_T\to\infty$, the leading eigenvector of $N$ estimates $v$ consistently, at rate $\gamma_T^{-1}$. In a neighbourhood of a consistent
estimate $\hat v$, write $v=\hat v+u/\gamma_T$ with a local parameter $u\in\CC^r$. Then $\gamma_Tvv^H=\gamma_T\hat v\hat v^H+(\hat vu^H+u\hat v^H)+O(\gamma_T^{-1})$,
and the density of $\xi$ is locally constant at this scale, so that the limit experiment for $(h,u)$ observes $h\Delta+(\hat vu^H+u\hat v^H)+\mathcal G$
with $u$ unrestricted. The map $u\mapsto\hat vu^H+u\hat v^H$ ranges over the tangent space $\mathcal T_{\hat v}$ of the rank-one Hermitian matrices at
$\hat v\hat v^H$, of real dimension $2r-1$, so that the efficient information for $h$ is $\|\Delta-P_{\mathcal T_{\hat v}}\Delta\|_F^2$ and
$\ell_N(\Delta)\to\EE\|P_{\mathcal T_v}\Delta\|_F^2/\|\Delta\|_F^2$ for $v\sim\CN(0,I_r)$. The law of $v$ is invariant under $U(r)$, and the traceless
Hermitian matrices form an irreducible representation of $U(r)$ of real dimension $r^2-1$, so that
$\EE\|P_{\mathcal T_v}\Delta\|_F^2=\|\Delta\|_F^2\,\trace(P_{\mathcal T_v}P_0)/(r^2-1)$, where $P_0$ is the orthogonal projection onto traceless matrices. The
tangent space is spanned by $\hat v\hat v^H/\|\hat v\|^2$, whose traceless part has squared norm $1-1/r$, and by $2(r-1)$ orthonormal traceless
directions $\hat vw^H+w\hat v^H$ with $w\perp\hat v$. Hence $\trace(P_{\mathcal T_v}P_0)=2r-1-1/r=(2r+1)(r-1)/r$, and dividing by $r^2-1$ gives
$(2r+1)/(r(r+1))$. A spectral estimator that subtracts the estimated rank-one component attains this loss in simulation (Table~\ref{tab:synth}).

(iii) The input law is a centred Gaussian with covariance $\frac12(\lambda_\parallel P_{E_\parallel}+\lambda_\perp P_{E_\perp})$ in real coordinates and is
invariant under $O(E_\parallel)\times O(E_\perp)$, a subgroup of $O(2TM)$. The component $f_\perp$ lies in the traceless symmetric representation of
the second factor, of dimension $D_\perp$, and $f_\parallel$ in a non-isomorphic representation of the first factor; Lemma~\ref{lem:orbit} with
$V=H_\perp$ gives the span bound. For $U(TM)$-equivariant learners the same argument applies to $U(E_\parallel)\times U(E_\perp)$, under which $f_\perp$
lies in the traceless Hermitian representation of the second factor, of real dimension $(T-1)^2M^2-1$. For algorithms, the subgroup acting on
$E_\perp$ fixes $f_\parallel$ and moves $f_\perp$ along a real or complex Grassmannian with $k=(T-1)M$; the argument of Theorem~\ref{thm:fl} applies within
$E_\perp$, with the same relative separation because the incoherent coordinates are isotropic, and with information per sample at most
$\frac12\log(1+\snr_y)$.
\end{proof}

\begin{remark}\label{rem:generalK}
For a general coherence matrix $K$ with eigenvalues $\kappa_j$, the local Bayes statistic is $\sum_ja_jy_j^H\Delta y_j$ with
$a_j=\kappa_j/(\kappa_j+\sigma^2)^2$, and the projection argument of part (ii)(a) gives
\[
\ell^{\mathrm{lin}}_N=1-\frac{\big(\sum_ja_jv_j\big)^2}{\sum_jv_j\,\sum_ja_j^2v_j},\qquad v_j=(\kappa_j+\sigma^2)^2,
\]
which is zero if and only if all $\kappa_j$ are equal, that is, $K=I$, by the Cauchy--Schwarz inequality. In the noiseless limit,
$\sum_ja_jv_j=\trace K=T$, $\sum_ja_j^2v_j=T$ and $\sum_jv_j=\|K\|_F^2$, so that $\ell^{\mathrm{lin}}_N=1-T/\|K\|_F^2=1-N_{\mathrm{eff}}/T$. For a stationary
fluctuating component with correlation $k(l)=\phi^{|l|}$, $N_{\mathrm{eff}}/T\to(1-\phi^2)/(1+\phi^2)$ and the loss tends to the constant
$2\phi^2/(1+\phi^2)$, whereas a persistent component makes $N_{\mathrm{eff}}$ bounded and the loss tend to one.
\end{remark}

\subsection{Structured scenes}

For a non-diffuse scene the input law is invariant only under the subgroup that preserves the eigenspaces of $S_\theta$, which yields a weaker
but explicit bound.

\begin{proposition}[Block-orbit bound]\label{prop:block}
Let $\rho=0$ and $\operatorname{vec}X\sim\sqrt s\,\CN(0,I_T\otimes\Gamma)$ with eigenpairs $(\lambda_k,v_k)$ of $\Gamma$, let $\tilde Q=V^HQV$
with $\trace(Q\Gamma)=0$, and let $w_{kl}=|\tilde Q_{kl}|^2\lambda_k\lambda_l$. Every $O(2TM)$-equivariant span learner satisfies
$\EE\|\hat f-f_Q\|^2\ge\frac{2\EE s^2}{T}\big(\sum_{k<l}w_{kl}-\frac{n}{4T^2}\max_{k<l}w_{kl}\big)$, and every $U(TM)$-equivariant span learner
satisfies the same bound with $2T^2$ in place of $4T^2$.
\end{proposition}

\begin{proof}
In the coordinates $a_{tk}=v_k^Hx_t$ the blocks $a_{\cdot k}\in\CC^T$ are, conditionally on $s$, independent isotropic Gaussian vectors, so
$\prod_kO(2T)$ preserves the law. The diagonal terms $\tilde Q_{kk}\frac1T\|a_{\cdot k}\|^2$ are invariant, and each off-diagonal term
$f_{kl}=\frac2T\operatorname{Re}(\tilde Q_{kl}\sum_t\bar a_{tk}a_{tl})$ lies in the irreducible representation $\RR^{2T}\otimes\RR^{2T}$ of the
$(k,l)$ factors, of dimension $4T^2$; these representations are pairwise non-isomorphic, and $\|f_{kl}\|^2=2\EE s^2w_{kl}/T$.
Lemma~\ref{lem:orbit} concludes.
\end{proof}

The bound scales as $T^2N_{\mathrm{eff}}$ with $N_{\mathrm{eff}}=\sum_{k<l}w_{kl}/\max_{k<l}w_{kl}$, the effective number of spatial-mode pairs that carry the
target. In simulations with a three-scatterer scene, the empirical thresholds of generic kernels remain close to the diffuse-scene values,
which suggests that the bound is not tight. We record the remaining questions.

\begin{conjecture}\label{conj:open}
(i) The $T^2M^2$ scaling of Theorem~\ref{thm:fl} also holds for coordinate-wise adaptive optimizers when the target is not aligned with the
input coordinates. (ii) For structured scenes, the threshold of inner-product kernels is governed by an effective dimension of order
$T^2\,\mathrm{erank}(\Gamma)^2$; the eigen-analysis of inner-product kernels under anisotropic inputs \citep{ghorbani2021linearized} is a natural
route.
\end{conjecture}

% ==================================================================
\section{Proofs for Section~\ref{sec:nuisance}}
\label{app:nuisance}

\begin{proof}[Proof of Proposition~\ref{prop:envinv}]
Adding $v$ to every frame leaves $x_t-\xbar$ unchanged and adds $v$ to $\xbar$. Since $\Sperp=\sum_t(x_t-\xbar)(x_t-\xbar)^H$, it is unchanged, and
the coherent look $\sqrt T\xbar$ shifts by $\sqrt Tv$. Writing $x_t=b_e+c_i+d_t+n_t$, the statistic $\Sperp$ is therefore a function of
$(d_t+n_t)_t$ alone, and its joint law with the label is determined by the conditional law of these terms given the label, which is the same in
all sessions and environments by assumption.
\end{proof}

\begin{proof}[Proof of Theorem~\ref{thm:session}]
(a) With $\phi$ alone, the terms $\gamma^\top\psi_i+u_i+\varepsilon$ act as noise of variance $s+v_b+v_w$ that is independent of $\phi$. Because $\phi$ is
independent across windows, $\EE[\Phi^\top\Sigma\Phi]=\trace(\Sigma)I$ for the design $\Phi$ and the block-structured noise covariance $\Sigma$, and the
standard Gaussian-design computation gives the risk $(s+v_b+v_w)(1+q/(mr-q-1))$, whose excess over $s+v_b+v_w$ is of order $q/(mr)$.

(b) Because $\psi$ is constant within sessions, its coefficient is identified only through the session means. After partialling out $\phi$,
which changes the risk by terms of order $q/(mr)$, the session means follow the Gaussian linear model $w_i=\gamma^\top\psi_i+\bar u_i$ with
$m$ observations, design $\Psi\in\RR^{m\times p}$ and noise variance $\bar v$. For $p<m-1$, $\EE\trace((\Psi^\top\Psi)^{-1})=p/(\tau^2(m-p-1))$, so that the
estimated coefficient contributes $\tau^2\EE\|\hat\gamma-\gamma\|^2=\bar v\,p/(m-p-1)$ to the test risk. For $p>m+1$, the minimum-norm interpolator has
bias $s(1-m/p)$ and variance $\bar v\,m/(p-m-1)$ \citep{hastie2022surprises}.

(c) Revealing $\beta$ to the learner cannot increase the Bayes risk. Given $\beta$, the residuals $y-\beta^\top\phi$ of session $i$ are
$\gamma^\top\psi_i+u_i+\varepsilon$, and their session mean is sufficient for $\gamma$, because the deviations from the mean are independent of
$\gamma$ and of $\psi$. The problem therefore reduces to Bayesian linear regression with $m$ observations, design $\Psi$, noise variance $\bar v$ and
prior $\mathcal N(0,\frac{s}{p\tau^2}I_p)$, whose posterior covariance is $(\Psi^\top\Psi/\bar v+\frac{p\tau^2}{s}I_p)^{-1}$. On a new session, the
Bayes predictor has risk $v_b+v_w$ plus $\tau^2$ times the trace of this covariance, which is $B_p(m)$ with $Z=\Psi/\tau$; the posterior mean is
ridge regression of the session means on $\psi$ with penalty $\bar vp\tau^2/s$. Adding a session adds a row to $Z$ and increases $Z^\top Z$ in the
positive semidefinite order, so that $B_p$ is non-increasing in $m$. For $m=0$, $B_p=s$. For $m\gg p$, $Z^\top Z\approx mI_p$ and
$B_p\approx p/(m/\bar v+p/s)\approx\bar v\,p/m$. For $m\ll p$, $Z^\top Z$ has $m$ nonzero eigenvalues close to $p$, which gives
$B_p\approx(p-m)s/p+m/(p/\bar v+p/s)=s-\frac mp\frac{s^2}{s+\bar v}$. The number of windows enters only through $\bar v=v_b+v_w/r\ge v_b$.

(d) If $s=0$, $\psi$ is independent of $y$, so that $\EE[y\mid\psi]=\EE y$, and any predictor that depends on $\psi$ alone adds its own variance
to the prior risk.
\end{proof}

\begin{proof}[Proof of Corollary~\ref{cor:keepcoh}]
By Theorem~\ref{thm:session}(a) and (b), retaining the coherent features changes the risk by $\bar v\,p/(m-p-1)-s$, up to terms of order
$q/(mr)$. This is negative if and only if $m-p-1>\bar vp/s$.
\end{proof}

% ==================================================================
\section{Proofs for Section~\ref{sec:wifi}}
\label{app:wifi}

\paragraph{Model with subcarriers.} A Wi-Fi packet provides $x_t\in\CC^{F\times A}$ for $F$ subcarriers and $A$ antennas, with
$x_t=e^{j\phi_t}D_{\tau_t}z_t+n_t$ and $D_\tau=\operatorname{diag}_f(e^{j2\pi f\tau})\otimes I_A$. For $\tau$ uniform over a period, the torus of
$(\phi,\tau)$ acts on the entry $((f,a),(f',b))$ of $x_tx_t^H$ by $e^{j2\pi(f-f')\tau}$, so that the invariants that are linear in $x_tx_t^H$ are
exactly the per-subcarrier blocks $x_fx_f^H\in\Herm(A)$; further invariants have degree at least four, for example
$x_{f,a}\bar x_{f',a}\bar x_{g,b}x_{g',b}$ with $f-f'=g-g'$.

\begin{proof}[Proof of Proposition~\ref{prop:hw}]
(a) The outer product determines $x$ up to a unit scalar, and $x\bar x_r$ determines $xx^H=c_rc_r^H/c_{r,r}$ whenever $c_{r,r}=|x_r|^2>0$; two
vectors with equal moduli but different relative phases have the same elementwise power without being related by a common phase. For
independent per-packet phases, the maximal invariant of the sequence under $U(1)^T$ is the tuple of per-packet outer products. For
$x=e^{j\phi}s_\theta+n$ with uniform $\phi$ and white Gaussian noise, the likelihood is proportional to
$\exp(-(\|x\|^2+\|s_\theta\|^2)/\sigma^2)I_0(2|s_\theta^Hx|/\sigma^2)$ and depends on $x$ only through $xx^H$, which is therefore sufficient.
(b) For $x\sim\CN(0,I)$, $\Cov(\langle A,xx^H\rangle,\langle B,xx^H\rangle)=\trace(AB)$, so the $L^2$ geometry of the features is the Frobenius
geometry on $V$, and the best linear predictor captures $\|P_VQ\|_F^2$ of $\|Q\|_F^2$. Unitary invariance gives
$\EE[\operatorname{vec}Q\operatorname{vec}Q^\top]=cP_0$, with $P_0$ the projector onto traceless matrices and $c=\EE\|Q\|_F^2/(M^2-1)$, hence
$\EE\|P_VQ\|_F^2=c(\dim V-\|P_VI\|_F^2/M)$. Elementwise power corresponds to the diagonal matrices ($\dim V=M$, $\|P_VI\|_F^2=M$), and conjugate
multiplication with $k$ references to $\{ue_r^H+e_ru^H\}$ for $r$ in the reference set ($\dim V=2kM-k^2$, $\|P_VI\|_F^2=k$). (c) With
$\hat\phi_t=\arg(s_0^Hx_t)=\phi_t+\varepsilon_t$ and $\varepsilon_t=\operatorname{Im}(s_0^H(d_t+n_t))/\sqrt{K_s}+O(1/K_s)$ for $\|s_0\|=1$,
$e^{-j\hat\phi_t}x_t-\sqrt{K_s}s_0=e^{-j\varepsilon_t}(d_t+n_t)+\sqrt{K_s}(e^{-j\varepsilon_t}-1)s_0$, which converges to
$P_{s_0^\perp}(d_t+n_t)+\operatorname{Re}(s_0^H(d_t+n_t))s_0$.
\end{proof}

% ==================================================================
\section{What invariance cannot provide: a hierarchical diffraction limit}
\label{app:diffraction}

Invariance reduces the number of labelled windows a learner needs, but it does not create information that the frames do not contain. The
results of this appendix adapt the moment-matching arguments of super-resolution theory \citep{donoho1992superresolution,moitra2015super,chen2021algorithmic}
to the covariance observations of speckle, in which each frame acts as one sample of the scene covariance. For a uniform linear array, $s(u)_m=e^{j\pi mu}$, the scene covariance is Toeplitz with entries $\widehat\mu(m-n)=\int e^{j\pi(m-n)u}d\mu(u)$,
where $\mu=\sum_kp_k\delta_{u_k}$ is the scatterer measure. Its total mass $\bar P=\mu(\RR)=P/M$ is the power received per channel, and we write
$\snr_0=\bar P/\sigma^2=\snr/M$ for the per-channel signal-to-noise ratio. Two
scenes supported in a window of width $D$ around $u_0$ have \emph{order} $q$ with constant $\kappa$ if their moments $m_r=\int(u-u_0)^rd\mu$ agree
for $r<q$ and $|m_q(\mu)-m_q(\nu)|\ge\kappa \bar P(D/2)^q$. Let
$\Phi_q(M,D)=\frac1{q!}\big(\sum_{\ell=1}^{M-1}2(M-\ell)(\pi\ell D/2)^{2q}\big)^{1/2}$, which is of order $M(\pi MD/2)^q/q!$.

\begin{lemma}\label{lem:moment}
If $(\mu,\nu)$ has order $q$ and $\pi(M-1)D/2\le1$, then $\|S_\mu-S_\nu\|_F\le2e\,\bar P\,\Phi_q(M,D)$; if moreover
$\pi(M-1)D/2\le\kappa(q+1)/(4e)$, then $\|S_\mu-S_\nu\|_F\ge\frac\kappa2\bar P\,\Phi_q(M,D)$.
\end{lemma}

\begin{proof}
$(S_\mu-S_\nu)_\ell=e^{j\pi\ell u_0}\sum_{r\ge q}\frac{(j\pi\ell)^r}{r!}(m_r(\mu)-m_r(\nu))$ with $|m_r|\le \bar P(D/2)^r$, so the tail is at most
$2\bar P\,x_\ell^qe^{x_\ell}/q!$ with $x_\ell=\pi|\ell|D/2$. The term $r=q$ has modulus at least $\kappa \bar Px_\ell^q/q!$, and under the second condition the
remaining terms contribute at most half of it. Finally $\|S_\mu-S_\nu\|_F^2=\sum_{\ell\neq0}(M-|\ell|)|(S_\mu-S_\nu)_\ell|^2$.
\end{proof}

\begin{theorem}\label{thm:diffraction}
Let $\rho=0$, let $(\mu,\nu)$ have order $q$ with $\pi(M-1)D/2\le1$ and $\snr_0\Phi_q\le1/(4e)$. Any test between $\mu$ and $\nu$ from $T$
independent frames with error at most $0.1$ requires $T\ge0.32\,e^{-2}(\snr_0\Phi_q)^{-2}$. If in addition $M\snr_0\le1$ and the lower
condition of Lemma~\ref{lem:moment} holds, the likelihood-ratio test reaches error $0.1$ with $T\le80.5\,(M+\snr_0^{-1})^2/(\kappa\Phi_q)^2$, so that
$T^\star\asymp(\snr_0\Phi_q)^{-2}$. For every $K$ there exist pairs of $K$-atomic scenes of order $q=2K-1$, so the number of frames needed
grows faster than exponentially in $K$, through the factor $q!$ in $\Phi_q$, when $MD<2/\pi$.
\end{theorem}

\begin{proof}[Proof sketch]
With $E=\Gamma_\nu^{-1/2}(S_\mu-S_\nu)\Gamma_\nu^{-1/2}$, the condition gives $\|E\|_{\mathrm{op}}\le\frac12$, and
$\KL=\sum_i(\lambda_i-1-\log\lambda_i)\le\|E\|_F^2\le\|S_\mu-S_\nu\|_F^2/\sigma^4$; Pinsker's inequality and tensorization give the lower bound. For
complex Gaussians the Bhattacharyya distance is $\sum_i[\log(1+e_i/2)-\frac12\log(1+e_i)]\ge\|E\|_F^2/12.5$ for $|e_i|\le\frac12$, with
$\|E\|_F\ge\|S_\mu-S_\nu\|_F/(M\bar P+\sigma^2)$, which gives the upper bound. The $K$-atomic pairs are the positive and negative parts of the
finite-difference weights $(-1)^i\binom{2K-1}{i}$ on $2K$ equispaced points, which annihilate polynomials of degree at most $2K-2$.
\end{proof}

Numerically, structure of order $q=4$ on a scale of $0.1$ beamwidths requires about $260$ frames at a per-channel signal-to-noise ratio of $40$\,dB, whereas structure of order $q=2$ is
resolved within a few frames; we conjecture that $T^\star\asymp\max\{1,(\snr_0\Phi_q)^{-2}\}$ also at high signal-to-noise ratio. The bound
concerns static spatial structure. On mmRadPose, linear readouts of dynamic features improve most on the hands (error $0.67$ of the prior across
subjects), which indicates that moving limbs are resolved through the Doppler and time dimensions; for dynamic tasks the theorem applies to
scatterers that are unresolved jointly in angle, range and velocity.

% ==================================================================
\section{Data, protocols and additional results}
\label{app:data}

\subsection{Datasets and raw-data processing}

\emph{HuPR} \citep{lee2023hupr}. Two TI IWR1843 radars (77\,GHz), three transmitters in time-division multiplexing and four receivers,
$256$ complex samples at $4.4$\,Msps with a slope of $60.012$\,MHz/$\mu$s, $64$ chirps per transmitter, ten frames per second, and a frame burst
of $13.8$\,ms. We used the raw ADC data of ten sequences (six with held postures, four with walking), and the camera-derived 2D pseudo-labels of
14 joints released with the dataset; radar and label frames were verified to be aligned within one frame by cross-correlating radar motion
energy with keypoint speed.

\emph{mmRadPose} \citep{engel2025advanced}. One TI IWR6843AOP radar (60\,GHz), twelve virtual channels on an L-shaped $4\times4$ grid, $64$
samples and $128$ chirps per transmitter, $15$ frames per second and about $32$\,ms of measurement per frame, with optical motion-capture labels
of 26 joints synchronized by a hardware trigger. We used all 429 recordings of twelve subjects, twelve activities and three orientations that the public release provides with both radar
and skeleton files.

\emph{RT-Pose} \citep{ho2024rtpose}. A TI MMWCAS four-chip cascaded radar (about 79\,GHz at the chirp centre) with twelve transmitters in
time-division multiplexing and sixteen receivers, giving 192 virtual channels of which 86 form a uniform linear array in azimuth; $256$ complex
samples at $5$\,Msps with a slope of $64.985$\,MHz/$\mu$s, $64$ loops of twelve chirps per frame (a frame burst of $50$\,ms) and ten frames per
second. We used the raw ADC data of eleven sequences selected to cover standing and walking subjects, indoor and outdoor scenes, single and
multiple persons, and occlusion by cardboard or plastic, together with the released 3D poses, which identify one subject per sequence. Range and
azimuth computed from the raw data agree with the labelled pelvis position (azimuth correlation $0.995$ and mean absolute error $1.1^\circ$ along a
walking trajectory). The released phase calibration was not applied, because it degraded this agreement; the coherence and effective-rank
statistics used here are invariant to fixed per-channel phases.

\emph{MMWiLoc} \citep{ding2025mmwiloc}. A TI AWR1843 radar with raw ADC data (two transmitters, four receivers, $256$ samples, $128$ loops,
$20$ frames per second, a frame burst of about $48.6$\,ms), and 2.4\,GHz Wi-Fi channel state information with two receive antennas and $501$
subcarriers at $20$ packets per second; we used the 13 recordings of the public repository, which contain walking trajectories without pose labels. The Wi-Fi files of this release
are in PicoScenes format with the antenna and subcarrier counts given here, which differ from the receiver described in the dataset paper; the
60\,GHz Wi-Fi beam measurements of the release were not used.

For radar data we applied a Hann-windowed range FFT, formed the static component of each frame as the mean over chirps, and obtained dynamic
components by removing that mean and applying a Doppler FFT. Coherence statistics were computed on the static component at the range cells of
the body: the cells with the highest dynamic energy for HuPR, mmRadPose and MMWiLoc, and the three cells at the labelled position for RT-Pose.
For a lag $l$ and the products $p_t=z_{t+l}\bar z_t$ over $n$ frame pairs, we report the square root of
$\big(|\sum_tp_t|^2-\sum_t|p_t|^2\big)/(n(n-1))$, normalized by the mean power and averaged over channels and cells. This estimator removes the
positive bias of $|n^{-1}\sum_tp_t|$, which is well known for coherence estimation in synthetic aperture radar \citep{touzi1999coherence} and is
about $0.05$ for zero coherence on these recordings. ``Mean removed'' subtracts, for each channel
and cell, the mean over the recording. The fourth-moment ratio was computed in one-second windows after removing the window mean, and
quasi-static windows are those in the lowest quartile of motion energy. The effective rank on RT-Pose was computed from the chirp-resolved
static component at the three body cells, after removing the recording mean, in one-second windows ($10$ frames, $64$ chirp loops and $3$ cells,
that is, $1920$ snapshots); sub-arrays of $M\le86$ channels are centred segments of the uniform linear array. For Wi-Fi, static referencing
estimates, for each subcarrier, the dominant eigenvector of the packet-averaged outer product across antennas and aligns each packet to its
phase.

\subsection{Learning protocols}

All label experiments on mmRadPose use the static component in the beam domain, obtained by a $4\times4$ two-dimensional FFT over the twelve
virtual channels, over $21$ range cells around the subject, averaged over a centred window of $W$ frames. Naive pooling uses the logarithm of
the average beam power, pool-then-power the logarithm of the power of the averaged beam vector, and the incoherent looks the logarithm of their
difference, which equals the average power of the de-meaned beams; the look-aware representation concatenates the last two. The readout is
principal component analysis with $100$ components followed by ridge regression. For every representation and every fold, the penalty is
selected from $\{10^{-1},10^0,\dots,10^6\}$ on a validation subject (the next subject in cyclic order) in the cross-subject protocol and on a
validation chunk in the within-recording protocol. The cross-subject protocol leaves out each of the twelve subjects in turn and trains on the
remaining ten; the within-recording protocol splits each recording into five contiguous chunks, tests on each chunk in turn with guard bands of
half a window, and fits one model pooled over all recordings. Confidence intervals are percentile intervals over $4000$ bootstrap resamples of
the twelve test subjects. The matrix-statistic experiment uses the entries of $N$, $\xbar\xbar^H$ and $\Sperp$ over the twelve virtual channels and the eleven range
cells nearest the subject, standardization and ridge regression without dimension reduction, with the penalty selected from
$\{10^0,\dots,10^7\}$. The network readout is a multilayer perceptron with two hidden layers of 256 ReLU units on the 100 principal components,
trained with Adam, early stopping on $10\%$ of the training frames and an $\ell_2$ penalty selected from $\{10^{-3},10^{-1}\}$; to bound the
computation, its training and validation frames are subsampled by a further factor of two and only the within-recording protocol is evaluated.
For HuPR, the control of Section~\ref{sec:experiments} uses an 8-element azimuth FFT per radar and $100$ components as for mmRadPose, and the
earlier experiments summarized below used $150$ components per feature family.

\subsection{Synthetic experiments}

The synthetic experiments simulate \eqref{eq:model} with $M=4$ or $8$ channels. Kernel experiments use noiseless labels, minimum-norm
interpolation with a ridge of $10^{-8}$ relative to the kernel trace, three to twenty random traceless targets and test sets of 3000 windows; the
reported $\pm$ values are standard deviations over targets. Network experiments use two hidden layers of width 256 with ReLU activations,
He-Gaussian initialization, minibatch stochastic gradient descent with momentum $0.9$ (or Adam), weight decay $10^{-4}$, early stopping on a $15\%$
validation split, label signal-to-noise ratio $4$, and three seeds. The session-rate experiment uses $q=10$, $r=50$, $v_b=v_w=1$, $\tau=3$ and 300
replications without a coherent signal, and the Bayes bound of Theorem~\ref{thm:session}(c) is checked with $q=10$, $p=24$, $\tau=3$,
$s=2$, $r=50$ and 400 replications. For $\rho=0.3$, the kernel thresholds at the relative error $\pi_\perp/2$ use $\sigma^2=0.01$, six random traceless
targets and logarithmic interpolation between grid points, and the network thresholds are read from the same learning curves of three seeds;
the $\pm$ values of network growth exponents are standard deviations over three seeds; over $T\in\{2,4,8\}$ the network threshold grows as $(T-1)^{1.47\pm0.02}$, and as $(T-1)^{1.88}$ between $T=4$ and $T=8$. The information losses are noiseless and use a random traceless target: the affine readout is least squares of $f_\Delta$ on all
entries of $N$ for $M=4$ and $2\times10^5$ windows; the pooled beam power is evaluated by nonparametric regression on $400$ quantile bins of
$4\times10^5$ draws; and the spectral estimator for part (c) uses $M=8$, $\rho=0.3$ and $T=512$, subtracts from $TN$ the leading eigencomponent
reduced by the expected bulk level $(T-1)(1-\rho)$, and weights the two parts by $a$ and $b$; its loss is computed from the covariance of the
estimate with the score.

\subsection{Additional results}

On HuPR with the within-recording protocol, the static component carried more pose information than the Doppler window retained by the
dataset's preprocessing (pelvis-relative error $0.53$ versus $0.79$ of the prior), and naive pooling outperformed pool-then-power on all five targets
examined, in agreement with Proposition~\ref{prop:order}(a). With a leave-one-sequence-out protocol on ten sequences, no representation improved on
the prior by more than about $8\%$, which we attribute to the small number of training sequences in light of the mmRadPose results. On mmRadPose,
in contrast, dynamic features outperformed the static component in both protocols, which indicates that the relative informativeness of static
and dynamic components depends on the activity (held postures in HuPR, exercises in mmRadPose). Under the unified protocol of Section~\ref{sec:experiments}, HuPR uses the static component of both radars in the 8-beam domain over the
range crop of the dataset, a penalty grid $\{10^{-1},\dots,10^6\}$ selected on a validation chunk, and confidence intervals from 4000 bootstrap
resamples of the ten sequences; pelvis-relative errors are measured in image pixels (prior error $11.5$ pixels).

On mmRadPose with windows of $W=32$ frames, the ratio of the look-aware statistic to naive pooling within recordings is $0.934$ $[0.927,0.941]$ on
raw data and $1.041$ after removing the recording mean, and the cross-subject ratio of the incoherent looks to naive pooling is $0.835$
$[0.807,0.860]$ on raw data and $0.962$ after removing the mean. For the held T-pose at $W=32$, the corresponding cross-subject ratio is $0.805$
$[0.742,0.867]$ on raw data and $0.967$ after removing the mean, and the within-recording ratio of the look-aware statistic to naive pooling is
$0.884$ on raw data.

\end{document}